\ifdefined\XeTeXrevision\else\pdfoutput=1\fi
\documentclass[11pt,a4paper]{article}

\ifdefined\XeTeXrevision\else\usepackage[utf8]{inputenc}\fi
\usepackage[T1]{fontenc}
\usepackage{lmodern}
\usepackage{microtype}
\usepackage[margin=1in]{geometry}
\usepackage{booktabs}
\usepackage{caption}
\usepackage{array}
\usepackage{tabularx,makecell,pifont}
\usepackage{amsmath,amssymb}
\usepackage{graphicx}
\usepackage{natbib}
\usepackage{xurl}
\usepackage{hyperref}
\usepackage{xcolor}
\usepackage{enumitem}
\usepackage{multirow}
\newcommand{\BenchName}{HelveticPII}
\newcommand{\BenchRepoURL}{https://github.com/FUenal/helveticpii}
\newcommand{\BenchSiteURL}{https://fuenal.github.io/helveticpii}

\newcommand{\cmark}{\ding{51}}
\newcommand{\xmark}{\ding{55}}
\newcommand{\pmark}{$\circ$}
\newcommand{\hd}[1]{\makecell[b]{#1}}
\newcolumntype{L}{>{\raggedright\arraybackslash}X}
\setcellgapes{1pt}

\hypersetup{
  colorlinks=true,
  linkcolor=blue!60!black,
  citecolor=blue!60!black,
  urlcolor=blue!60!black,
  pdfauthor={Fatih Uenal},
  pdftitle={Swiss-Bench PII (SBP-004): HelveticPII, a Multi-Layer Benchmark for Offline Multilingual Swiss Document Redaction Beyond Flat-Text NER}
}

\title{\textbf{Swiss-Bench PII (SBP-004): HelveticPII, a Multi-Layer Benchmark for Offline Multilingual Swiss Document Redaction Beyond Flat-Text NER}}

\author{
  Fatih Uenal\\
  Department of Computer Science, University of Colorado Boulder\\
  \texttt{fatih.uenal@colorado.edu}
}

\date{December 2026}

\begin{document}
\maketitle

\begin{abstract}
Flat-text PII benchmarks miss three failure classes in Swiss document redaction: checksum identifiers next to legal citations that must stay readable, non-text leaks (QR-bills, scans, embedded images), and spreadsheets.
HelveticPII is a versioned benchmark that tests all three, with synthetic, external, and forensic suites and 318 human-verified real Swiss files.
I compare six open-source detector configurations and nine local LLMs, including the Swiss Apertus models, with CH-RefStack, a closed-source reference pipeline.
In a held-out evaluation, CH-RefStack was frozen and run once on new public documents in five languages, annotated by a frontier language model and verified by the author.
On the 80 documents of the main analysis, it masks 99.1\% of core PII characters (names, contacts, birth dates, case IDs) and misses 5 of 924 core entities entirely, against 65.1--85.6\% and 175--411 for the open detectors; its all-PII F1 is 85.2\% against 48.3--64.1\%.
On the three failure classes: it leaves 0 of 101 AHV numbers exposed in private files and keeps 86.1\% of legal-citation characters readable; it passes 98 of 100 preregistered export tests, 68 of which fail without its QR and embedded-media guards; and local LLMs reading spreadsheets as flat text leak 56--88\% of entities.
On private prose, local LLMs of up to 169 GiB trail the 0.78 GiB pipeline by 14--56 points of recall.
On 124 public documents, the two Apertus 8B models (community 8-bit conversions) leak 53.4\% and 75.0\% of entities against 18.3\% for CH-RefStack; the newer one erases only 2.8\% of legal citations.
The cost is precision: mmBERT-base masks less non-PII text (0.8\% vs.\ 2.6\%).
In a timed pilot with one reviewer on ten complete municipal documents, correcting the pipeline's marks took 61\% less time than marking by hand.
Code, scorers, and frozen results are released; version 1.0 is a first release that will grow.
\end{abstract}

\section{Introduction}
\label{sec:intro}

Swiss law firms, fiduciaries, clinics, and public agencies routinely sanitize multilingual dossiers (German, French, Italian, Romansh, and English) across PDFs, Excel workbooks, Word documents, and legacy binary \texttt{.doc} files before external disclosure or AI-assisted analysis.
Under the revised Swiss Federal Act on Data Protection (nDSG / FADP, SR 235.1) \citep{ndsg2023} and sectoral secrecy duties, uploading unredacted files to external cloud APIs creates direct legal exposure, amplified by evidence that LLMs leak memorized PII \citep{lukas2023analyzing} and infer sensitive personal attributes from unstructured text at inference time \citep{staab2024beyond}.
Offline local redaction has therefore become a practical baseline requirement; benchmark code and frozen baselines are released at \url{\BenchRepoURL}, with versioned leaderboards at \url{\BenchSiteURL}.

Yet most PII benchmarks measure token- or character-level F1 on flat text \citep{pilan2022tab,gretel2024pii,vats2026redact}.
Four operational realities in Swiss document workflows make plain-text leaderboards insufficient:
\begin{enumerate}[leftmargin=1.5em]
  \item \textbf{Swiss checksum identifiers and legal citation preservation.} Real dossiers combine checksum-governed national identifiers (13-digit EAN-13 AHV/AVS numbers starting with \texttt{756}, Mod-11 UID/IDE/IDI \texttt{CHE-XXX.XXX.XXX} company tax identifiers, ISO 13616 Mod-97 CH/LI IBANs and QR-IBANs, and SIX Mod-10 recursive 27-digit QRR references) with statutory and judicial references (\texttt{Art.\ 123 StGB}, \texttt{BGE 145 III 20}, \texttt{BGer 4A\_215/2024}, courts, and authorities) that must remain readable (\texttt{KEEP\_LEGAL}).
  \item \textbf{Non-text forensic leakage surfaces.} SIX QR-bill payment slips \citep{six2022qrbill} embed complete creditor and debtor IBANs, names, and postal addresses inside raster or vector graphics that text-only NER never sees. Excel workbooks can hide personal data inside embedded media and metadata, while legacy binary \texttt{.doc} files can carry unredacted fast-save buffers or VBA macros.
  \item \textbf{Tabular collapse under text flattening.} Real ERP and clinical spreadsheets contain headerless blocks, transposed key-value tables, merged multi-row headers, and compound \texttt{Name + DOB} cells. On nine private development spreadsheets, flattening leaves flat dual-ONNX NER (\texttt{S0}/\texttt{S6}) at 41.4--57.6\% micro non-PII readability and standalone local LLMs (2.85--169.3 GiB MLX checkpoints) at 10.4--51.6\% F2; flat NER still matches or beats structure-aware classification on leak and recall there (Section~\ref{sec:tables}), so the measured cost of flattening is readability and speed, not recall.
  \item \textbf{Permissive licensing and human-in-the-loop accountability.} Deployments that ship to commercial users need permissive licenses (Apache-2.0 / MIT / BSD), which rules out non-commercial (\texttt{CC BY-NC}) NER weights and AGPL PDF libraries. Because probabilistic NER cannot guarantee zero leaks on unseen prose, evaluation must separate deterministic forensic checks (recorded in a post-export audit log) from probabilistic text detection that requires human review.
\end{enumerate}

\paragraph{Contributions.}
I make five contributions:
\begin{itemize}[leftmargin=1.5em]
  \item \textbf{\BenchName{} resource package:} a partly open multi-layer benchmark with an internal preregistration, original CC BY 4.0 Swiss synthetic and adversarial corpora ($n=54$ and $n=30$), a frozen 11-label Swiss annotation schema (\texttt{taxonomy\_v1.json}), disjoint pinned Gretel-400 indices, a connector-only SwissNER-800 harness, an external-spec SIX QR-bill and OOXML conformance generator ($n=100$), an 18-case five-format stress suite, a three-tier OCR degradation suite (162 views), a 200-table adversarial tabular suite, and a separate post-export forensic auditor (the stress, OCR, and adversarial-table suites are released as scores, not as files; Appendix Table~\ref{tab:datasheet}). I also report aggregate-only evaluation across 318 human-verified real Swiss files ($n=124$ public official notices, forms, and scanned PDFs in DE/FR/IT/RM; $n=150$ newly collected public documents in DE/FR/IT/RM/EN, held out from pipeline development; $n=16$ public \texttt{.xlsx}/\texttt{.csv} spreadsheets; and $n=28$ private local mixed-sector files that are never published).
  \item \textbf{Cross-baseline audit:} I compare open-source non-LLM PII detectors (Microsoft Presidio, Presidio with open Swiss checksum recognizers, GLiNER2, Horizon-Labs mmBERT-small/base, and standalone GHEIM) and nine local MLX LLMs (six general Qwen/GLM checkpoints, Inkling-2-Mini, and the Swiss-developed \texttt{Apertus-8B-Instruct-2509} and \texttt{Apertus-v1.5-8B}) with \texttt{CH-RefStack}, an offline reference pipeline built from Apache-2.0/MIT/BSD components, measuring Swiss identifier blindness and legal-citation over-redaction, and documenting a gap between Gretel-style and real-document scores that is consistent with, but does not establish, training-distribution overlap.
  \item \textbf{Held-out evaluation and review time:} the pipeline was frozen and run once on 150 newly collected public documents, and the six open configurations were run on the same texts. On the 80 documents of the main analysis the pipeline masks 99.1\% of core PII characters against 65.1--85.6\% for the open detectors (Section~\ref{sec:heldout}). A timed pilot on twenty complete public documents measures review time with and without the pipeline's marks.
  \item \textbf{Multi-format and tabular diagnostics:} I report the frozen, preregistered conformance run (98/100), a post-fix descriptive rerun (100/100), and a guard-disabled ablation (68/100 failures), and compare flat-text with structure-aware spreadsheet redaction on 25 real Swiss spreadsheets (16 public and 9 private ERP/clinical exports).
  \item \textbf{Versioned benchmark and reproducibility infrastructure:} code, frozen versioned JSON baselines, a build script that regenerates the site data from them and checks the numbers in this paper, and a benchmark site (\url{\BenchSiteURL}) maintained as a versioned resource for Swiss PII detection, with scheduled v1.1 expansions covering 70B and multimodal \texttt{Apertus} checkpoints and second-annotator agreement. The document counts and systems of v1.0 are a starting point; the human-annotated real-world cohorts will grow substantially in the next versions.
\end{itemize}

\section{Related Work and Comparison with Existing Benchmarks}
\label{sec:related_work}

\paragraph{Text anonymization and multilingual PII benchmarks.}
\citet{lison2021anonymisation} surveyed text anonymization methods and distinguished surface NER masking from contextual re-identification risk.
The Text Anonymization Benchmark (TAB) \citep{pilan2022tab} established human-annotated evaluation for English legal anonymization on European Court of Human Rights rulings, separating direct from quasi-identifiers and motivating recall-weighted scoring, and the 2014 i2b2/UTHealth shared task \citep{stubbs2015i2b2} did the same for English clinical narratives.
The MAPA project \citep{mapa2020} built identifier removal for public administrations across official EU languages.
Synthetic resources include \nolinkurl{gretelai/synthetic_pii_finance_multilingual} \citep{gretel2024pii}, the ai4privacy \texttt{pii-masking-400k} corpus in six languages \citep{ai4privacy2024}, SPY \citep{spy2025}, and REDACT \citep{vats2026redact}, a controlled synthetic benchmark spanning 25 languages and 51 entity types; PII-Bench \citep{piibench2025} evaluates query-aware privacy protection.
Privacy analyses of language models show both training-time PII leakage despite scrubbing \citep{lukas2023analyzing} and inference-time attribute extraction from unredacted prompts \citep{staab2024beyond}.

\paragraph{Swiss PII detection, legal anonymization, and Swiss-developed open LLMs.}
This paper extends the earlier Swiss-Bench evaluations of Swiss legal and regulatory reasoning \citep{uenal2026swissbench} and of LLM reliability and adversarial security in Swiss regulatory settings \citep{uenal2026swissbench003} to offline multilingual document redaction.
\citet{niklaus2023sfsc} extended the Swiss Federal Supreme Court's existing anonymization software (Anom2) with BERT-based NER trained on paralegal-annotated rulings in German, French, and Italian, finding that legal-domain pretraining improves F1 by more than 5\% over generic models.
\citet{vamvas2023swissbert} introduced SwissBERT and the four-language (DE/FR/IT/RM) \texttt{SwissNER} news benchmark.
Closest to the Swiss NER layer, \citet{gheim2026} released \texttt{gheim-ch-pii-212k} (212,503 multilingual Swiss chunks combining court rulings, federal parliamentary records, Swiss-filtered web and Romansh text, and synthetic gap-fill) with the Apache-2.0 \texttt{gheim-ch-560m} token classifier for local round-trip anonymization.
On the generative side, the Swiss AI Initiative (ETH Zurich, EPFL, and CSCS) released \texttt{Apertus} (8B and 70B, Apache-2.0) \citep{apertus2025}, trained on 15 trillion tokens across more than 1,800 languages including German, French, Italian, and Romansh with the Goldfish objective to limit memorization, followed by the \texttt{Apertus~1.5} family \citep{apertus2026}.
\texttt{Apertus} addresses training-time compliance and memorization, whereas local redaction under the nDSG/FADP is an inference-time detection and file-sanitization task; v1.0 evaluates \texttt{Apertus-8B-Instruct-2509} and \texttt{Apertus-v1.5-8B} (Sections~\ref{sec:swiss_eval} and~\ref{sec:llm_ladder}), and 70B checkpoints are scheduled for v1.1.
General multilingual PII detectors evaluated here include Microsoft Presidio \citep{presidio2024}, \nolinkurl{bardsai/eu-pii-anonimization-multilang} \citep{bardsai2026}, GLiNER/GLiNER2-PII \citep{zaratiana2024gliner,gliner2_2026}, whose PII checkpoint covers seven languages (en, fr, es, de, it, pt, nl) and no Romansh, and the mmBERT-based \citep{mmbert2025} \nolinkurl{Horizon-Labs/pii-redactor} models \citep{horizon2026}.

\paragraph{Document-layer and PDF redaction forensics.}
Real document formats can defeat surface text masking: \citet{bland2023story} showed that residual glyph positions and spacing operators break PDF text redaction across major commercial editors, and \citet{hill2016mosaicing} showed that mosaicing and blurring do not reliably hide document text.
In Switzerland, SIX QR-bills \citep{six2022qrbill}, scanned overlays, embedded OOXML media, and binary \texttt{.doc} files introduce analogous non-text leakage vectors that text-only PII benchmarks omit.

Table~\ref{tab:bench_compare} contrasts \BenchName{} with prior PII and Swiss NER resources.
To my knowledge, no existing resource jointly evaluates human-annotated real Swiss prose and spreadsheets, Swiss checksum identifiers paired with \texttt{KEEP\_LEGAL} preservation, and post-export multi-format forensics under an preregistered protocol.

\begin{table}[!tbp]
\centering
\caption{\BenchName{} compared with existing PII anonymization and Swiss NER resources (\cmark{} yes, \xmark{} no, \pmark{} partial; for \BenchName{} the last mark is partial because the preregistration is internal): TAB \citep{pilan2022tab}, i2b2 2014 \citep{stubbs2015i2b2}, SwissNER \citep{vamvas2023swissbert}, Federal Supreme Court rulings \citep{niklaus2023sfsc}, Gretel finance \citep{gretel2024pii}, ai4privacy \citep{ai4privacy2024}, GHEIM-CH-212k \citep{gheim2026}, and REDACT \citep{vats2026redact}.}
\label{tab:bench_compare}
\footnotesize
\setlength{\tabcolsep}{3pt}
\begin{tabular}{@{}llcccccc@{}}
\toprule
Resource & Languages & \hd{Real human-\\annotated docs} & \hd{CH\\checksums} & \hd{KEEP\_\\LEGAL} & \hd{Real\\tables} & \hd{File\\forensics} & \hd{Prereg.} \\
\midrule
TAB & EN & \cmark{} (ECHR) & \xmark & \pmark & \xmark & \xmark & \xmark \\
i2b2 2014 & EN & \cmark{} (clinical) & \xmark & \xmark & \xmark & \xmark & \xmark \\
SwissNER & DE/FR/IT/RM & \cmark{} (news) & \xmark & \xmark & \xmark & \xmark & \xmark \\
FSC rulings & DE/FR/IT & \cmark{} (rulings) & \xmark & \xmark & \xmark & \xmark & \xmark \\
Gretel finance & multi & \xmark{} (synthetic) & \xmark & \xmark & \xmark & \xmark & \xmark \\
ai4privacy 400k & 6 languages & \xmark{} (synthetic) & \xmark & \xmark & \xmark & \xmark & \xmark \\
GHEIM-CH-212k & DE/FR/IT/RM/EN & \pmark{} (hybrid) & \cmark & \xmark & \xmark & \xmark & \xmark \\
REDACT & 25 languages & \xmark{} (synthetic) & \xmark & \xmark & \xmark & \xmark & \xmark \\
\midrule
\BenchName{} (this work) & DE/FR/IT/RM/EN & \cmark{} (318) & \cmark & \cmark & \cmark{} (25) & \cmark & \pmark \\
\bottomrule
\end{tabular}
\end{table}

\section{Benchmark Design, Construction, and Governance}
\label{sec:methodology}

\subsection{Frozen 11-Label Swiss Taxonomy (\texttt{taxonomy\_v1})}
\label{sec:taxonomy}

\BenchName{} locks an 11-label annotation schema (\nolinkurl{suites/taxonomy_v1.json}) separating ten redactable PII categories from one explicit legal-preservation control class:
\texttt{PER} (natural person names),
\texttt{CH\_AHV} (EAN-13 validated 13-digit \texttt{756.XXXX.XXXX.XX} numbers),
\texttt{CH\_UID} (Mod-11 validated \texttt{CHE-XXX.XXX.XXX} company tax identifiers mapped to category \texttt{company\_tax\_id}),
\texttt{CH\_IBAN} (ISO 13616 Mod-97 CH/LI IBANs and QR-IBANs),
\texttt{ADDR\_PLZ} (street addresses and Swiss postal-code/municipality lines),
\texttt{ORG} (private organizations, clinics, insurers, and employers),
\texttt{CONTACT} (emails and phone/fax numbers),
\texttt{MED\_CASE\_ID} (clinical episode, patient, or docket IDs),
\texttt{OTHER\_ID} (invoice/policy/customer IDs, Swiss metering-point POD IDs, foreign IBANs),
\texttt{DOB} (natural-person birth dates, excluding routine invoice or service dates under an opt-in policy),
and \texttt{KEEP\_LEGAL} (Swiss statutes, federal/cantonal court citations such as \texttt{BGE}/\texttt{ATF}/\texttt{DTF}/\texttt{BGer}, and public judicial or regulatory authorities).

\subsection{Corpus Selection, Swiss Privacy Constraints, and Three-Tier Coverage}
\label{sec:corpus_methodology}

Constructing a representative Swiss PII benchmark confronts a hard statutory boundary.
Under the nDSG (SR 235.1) \citep{ndsg2023} and professional secrecy statutes (Art.\ 321 StGB for medical, legal, and fiduciary secrecy; Art.\ 47 BankG for banking secrecy), real private Swiss medical records, bank statements, payroll ledgers, tax filings, and AHV/AVS numbers (\texttt{CH\_AHV}) cannot legally be redistributed in a public benchmark.
Any single-source evaluation therefore has a structural blind spot: public Swiss documents are authentic and auditable yet omit private clinical, banking, payroll, and \texttt{CH\_AHV} records; private files capture enterprise and clinical heterogeneity yet cannot be published raw; and synthetic corpora cover all four national languages plus rare checksum identifiers yet cannot replace real-world noise.

\BenchName{} addresses this trade-off with an explicitly scoped \textbf{three-tier corpus architecture} summarized in Table~\ref{tab:coverage_matrix}:
\begin{enumerate}[leftmargin=1.5em]
  \item \textbf{Tier 1A: public official Swiss documents (\nolinkurl{public_real_ch_124}, $n=124$).}
  I harvested 124 unique documents from legally public Swiss official sources with SHA-256 provenance and zero duplicate content hashes (48 DE, 41 FR, 29 IT, 6 RM; 51 PDFs including 3 zero-text-layer scans, 70 TXT, 3 DOCX; 2,443 gold spans = 1,456 PII + 987 \texttt{KEEP\_LEGAL}).
  The cohort has three strata: (i)~\emph{PII-dense official filings} ($n=68$: 42 SHAB/SOGC commercial registry, bankruptcy, debt-enforcement, probate, and official-call PDFs plus 26 SIMAP procurement notices); (ii)~\emph{legal and regulatory \texttt{KEEP\_LEGAL} controls} ($n=38$: 14 \texttt{admin.ch} notices, 12 \texttt{parlament.ch} motions, and 12 publicly accessible Swiss Federal Supreme Court \texttt{bger.ch} rulings, pseudonymized by the Court as \texttt{A.\_}/\texttt{X.\_} and included as \texttt{KEEP\_LEGAL} over-redaction and readability controls; their reference annotations still hold 30 of the cohort's 1,456 PII spans, which count in every cohort-level score); and (iii)~\emph{multilingual, non-legal, and multi-format diversity} ($n=18$: 6 Romansh \texttt{rm-CH} Canton Graub\"unden notices from \texttt{gr.ch}, 3 Swissmedic pharmacovigilance DHPC PDFs in DE/FR/IT, 3 Swiss charity QR-bill PDFs adding 12 real \texttt{CH\_IBAN} spans, 3 official cantonal/federal \texttt{.docx} forms in DE/FR/IT, and 3 zero-text-layer scanned Swissmedic recall PDFs processed offline with RapidOCR).
  All 124 documents were first annotated manually by the author. To avoid circular bias toward the evaluated offline ONNX models, the documents were then annotated independently by two frontier cloud LLMs (Claude Opus 5.5 and ChatGPT Sol at high reasoning effort) plus the benchmark's open Swiss checksum recognizers (the released \nolinkurl{swiss_rules.py}, which implements the same public checksum standards as the pipeline's rule layer), and the machine annotation was cleaned by an automated zero-overlap QA pass (deduplication, boundary and label fixes). The manual and the machine annotation were then compared, and the author adjudicated every document in a final pass in Label Studio (0 offset errors). Neither \texttt{CH-RefStack} nor any evaluated baseline took part in the labelling.
  The harvester is query-based: re-running it retrieves the notices current at that time, not the identical 124 documents. The frozen cohort is identified by one corpus-level SHA-256 digest only, so third parties cannot rebuild it.

  \item \textbf{Tier 1C: newly collected public documents, held out (\nolinkurl{public_real_ch_150}, $n=150$).}
  A second public cohort serves the held-out evaluation of a frozen pipeline snapshot (Section~\ref{sec:heldout}): 150 documents from public Swiss sources with SHA-256 provenance (69 DE, 38 FR, 25 IT, 16 RM, 2 EN; 89 native PDFs and 61 texts from HTML pages and data feeds; 140 published in 2026; 5,181 gold spans = 2,582 PII + 2,599 \texttt{KEEP\_LEGAL}).
  By kind, the cohort holds 70 federal and cantonal court rulings, 24 theses and interviews from an open university repository, 16 Romansh news articles, 10 decisions of administrative and regulatory authorities, 10 municipal council records, 6 commercial-register notices, 6 items of parliamentary business, 4 public tenders, and 4 federal news items.
  107 of the 150 texts are excerpts of at most about 6,000 characters (88 taken from the start of the document; for 19 court rulings, the header followed by the considerations), 23 are complete texts, and 20 are previously collected reserve texts used as stored.
  The new harvest excluded sources whose terms require written consent or disallow automated retrieval; the reserve texts include six commercial-register notices and four federal news items whose reuse terms are unresolved. Only aggregate results are distributed for this cohort.
  Every document was first annotated by a frontier language model (Claude Opus 5.5) that read the text under a written conventions sheet, and a second model (GPT-6.2 Sol) reviewed these suggestions. The author then reviewed every document in Label Studio. Amendments from a further model review (named streets without a house number, labels of public authorities) were incorporated with the author's approval, after which the reference was frozen and hashed. The reference was not adjudicated by an independent legal expert. No detector, pipeline component, or evaluated system processed the documents before the run, and neither annotating model is among the evaluated systems.
  Three labels were added for this cohort so that scoring conventions can be compared: postal addresses of courts and public offices, members of the bench, and cited federal docket numbers. Under the scoring fixed before the run they count as addresses, persons, and identifiers.

  \item \textbf{Tier 1B: public Swiss spreadsheets (\nolinkurl{public_real_tabular_ch_16}, $n=16$).}
  I collected 16 legally public Swiss spreadsheets (2 \texttt{.xlsx} and 14 \texttt{.csv}, 17 sheets, 8,131 exact-offset spans) and adjudicated them column by column in an offline local table annotator.
  The split pairs 6 Swiss PII/contact directories (Swiss Federal Parliament OData tables, Kanton Basel-Landschaft nursing homes, Kanton Graub\"unden ski schools, including Swiss LV95/GPS building coordinates tagged \texttt{ADDR\_PLZ}) with 10 cantonal statistical and four-language voting tables from \texttt{opendata.swiss}.
  Even for these public records, raw personal names are not committed to the repository; only the query-based harvester, one corpus-level SHA-256 digest per cohort, and aggregate metrics are published.

  \item \textbf{Tier 2: private local-only mixed-sector pilot ($n=28$: 19 prose + 9 spreadsheets).}
  Pre-pseudonymized local healthcare, legal/administrative, and ERP/operational records across seven formats (12 \texttt{.pdf}, 6 \texttt{.txt}, 4 \texttt{.xlsx}, 2 \texttt{.tsv}, 2 \texttt{.html}, 1 \texttt{.docx}, 1 \texttt{.json}; text extraction: 16 from the native file format, 11 read as plain text, 1 scanned PDF through OCR; 101 unique checksum-valid surrogate \texttt{CH\_AHV} values; 839 spreadsheet columns, 128 of them gold PII columns) supply private-sector validation that cannot be distributed in Tier~1.
  None of these files, raw texts, filenames, or document identifiers are published, committed to git, or sent to external cloud APIs; I report only aggregate metrics; no digest or other fingerprint of the files is published (see the Ethics and Data Statement).
  The gold standard for the 22 files annotated in Label Studio started from pre-annotations by an early version of the pipeline's own detector, which were corrected manually: of 2,377 pre-annotated spans, 657 were kept unchanged, 37 edited, and the rest deleted, and 319 spans were added (1,013 final spans). The other six spreadsheets were annotated column by column in the table annotator.
  Both the 19 prose documents and the 9 spreadsheets were scored iteratively during v2 pipeline development (a development-informed descriptive case series; Section~\ref{sec:tables} and Limitation~2).

  \item \textbf{Tier 3: open synthetic, adversarial, OCR, and forensic suites.}
  Tier~3 provides five-language (DE/FR/IT/RM/EN) coverage with 13 sector and genre tags (\nolinkurl{synthetic_ch_v1}, $n=54$, dev), hard homograph and bilingual traps (\nolinkurl{adversarial_hard_prose_ch_v1}, $n=30$, dev), a three-tier OCR degradation diagnostic derived from the dev suite (\nolinkurl{ocr_degradation_v1}: 54 native T0 views plus 108 rendered T1/T2 pages, 162 views), 200 adversarial tables (unit test and stress), 100 multi-format conformance exports (confirmatory), and 18 five-format stress cases (regression), alongside pinned external \nolinkurl{gretel_finance_heldout_400} (confirmatory) and connector-only \texttt{SwissNER-800} (exploratory).
  The two synthetic corpora, the conformance generator, and the export auditor are released under CC BY 4.0 / Apache-2.0; the OCR, stress, and adversarial-table suites are released as scores only, because their scripts depend on the pipeline's interfaces.
\end{enumerate}

\begin{table}[!tbp]
\centering
\caption{Three-tier corpus coverage matrix of \BenchName{} v1.0 (318 human-verified real Swiss files and 510 unique synthetic or forensic test instances, or 564 counting the 54 native T0 OCR views; 184 of the 510, the two synthetic corpora and the 100 conformance exports, are released as files or generator output, the rest as scores only).}
\label{tab:coverage_matrix}
\footnotesize
\setlength{\tabcolsep}{3.5pt}
\begin{tabularx}{\textwidth}{@{}>{\raggedright\arraybackslash}p{2.35cm} r >{\raggedright\arraybackslash}p{2.75cm} L >{\raggedright\arraybackslash}p{1.75cm} >{\raggedright\arraybackslash}p{2.1cm}@{}}
\toprule
Tier / suite & Count & File types & Sectors / genres & Languages & Public release \\
\midrule
1A: public documents & 124 & 51 \texttt{.pdf} (3 scans), 70 \texttt{.txt}, 3 \texttt{.docx} & SHAB (42), SIMAP (26), legal controls (38), RM notices (6), pharma DHPC (3), charity QR-bills (3), forms (3), scans (3) & 48 DE, 41 FR, 29 IT, 6 RM & Query-based harvester, corpus SHA-256, aggregates \\
1C: held-out public documents & 150 & 89 \texttt{.pdf}, 61 HTML and feed texts & Court rulings (70), theses and interviews (24), Romansh news (16), authority decisions (10), council records (10), register notices (6), parliament (6), tenders (4), federal news (4) & 69 DE, 38 FR, 25 IT, 16 RM, 2 EN & Aggregates \\
1B: public spreadsheets & 16 & 2 \texttt{.xlsx}, 14 \texttt{.csv} (17 sheets) & Parliament and cantonal PII directories (6), cantonal statistical and voting tables (10) & 15 DE, 1 FR (4-language columns) & Query-based harvester, corpus SHA-256, aggregates \\
2: private pilot & 28 & 12 \texttt{.pdf}, 6 \texttt{.txt}, 4 \texttt{.xlsx}, 2 \texttt{.tsv}, 2 \texttt{.html}, 1 \texttt{.docx}, 1 \texttt{.json} & Healthcare and clinical, legal and administrative, ERP and operational (101 unique surrogate \texttt{CH\_AHV} values) & DE/FR & Aggregates only \\
\midrule
3: synthetic, hard, OCR & 246 & 84 \texttt{.txt}, 162 OCR views & 13 sector and genre tags (among them legal, medical, HR, wealth, insurance, banking, real estate, QR-bill) & DE, FR, IT, RM, EN & CC BY 4.0 (JSONL); OCR views: scores only \\
3: forensics, tables & 318 & 60 \texttt{.pdf}, 36 \texttt{.xlsx}, 4 \texttt{.docx}, 15 \texttt{.eml}, 3 \texttt{.doc}, 200 \texttt{.tsv} & SIX QR-bills, embedded OOXML media, legacy \texttt{.doc}, 6 table archetypes & DE, FR, IT, EN & Conformance generator and auditor (Apache-2.0); stress and table suites: scores only \\
\bottomrule
\end{tabularx}
\end{table}

\subsection{Suites, Exposure Discipline, and Separate Export Auditor}
\label{sec:suites}

Eight suites are registered in an exposure ledger (\nolinkurl{suites/dataset_access_ledger_v1.json}): the two synthetic suites, SwissNER-800, the Gretel development and held-out splits, the conformance development and held-out exports, and the private pilot, which appears there under its original identifier \nolinkurl{private_healthcare_pilot_28}. Later v1.0 additions (\nolinkurl{public_real_ch_124}, \nolinkurl{public_real_ch_150}, \nolinkurl{public_real_tabular_ch_16}, \nolinkurl{ocr_degradation_v1}, the 18-case stress suite, and the 200 adversarial tables) are documented in Table~\ref{tab:coverage_matrix} and Appendix Table~\ref{tab:datasheet}, following dataset-documentation practice \citep{gebru2021datasheets}. The suites by role:
\begin{itemize}[leftmargin=1.5em]
  \item \textbf{Original synthetic Swiss suites (\texttt{dev}, CC BY 4.0):} \nolinkurl{synthetic_ch_v1} ($n=54$ Swiss legal, clinical, and administrative documents) and \nolinkurl{adversarial_hard_prose_ch_v1} ($n=30$ untitled-prose, homograph, and bilingual documents). Both were used during pipeline development, so scores on them are development results, not held-out evidence.
  \item \textbf{Confirmatory external multilingual suite (\texttt{confirmatory\_test}, Apache-2.0):} disjoint pinned indices (\nolinkurl{gretel_finance_heldout_400_ids.json}) for \nolinkurl{gretel_finance_heldout_400} ($n=400$: 100 each in DE, FR, IT, EN), untouched before protocol freeze.
  \item \textbf{Exploratory four-language Swiss news (\texttt{exploratory\_ood}):} connector-only harness for \texttt{SwissNER-800} \citep{vamvas2023swissbert} (200 paragraphs each in DE, FR, IT, RM; PER only); copyrighted news text is never redistributed.
  \item \textbf{Multi-format forensic conformance (\texttt{confirmatory\_test}, $n=100$), five-format stress ($n=18$), and OCR degradation (162 views):} an external-spec generator builds SIX SPC 0200 QR-bill PDFs following Implementation Guidelines v2.2 (35 digital, 20 scanned; v2.2, \citealp{six2022qrbill}, has since been superseded by v2.3 and v2.4), 20 clean \texttt{.xlsx} workbooks, 10 \texttt{.xlsx} files with embedded QR images, and 15 Swiss EML messages, audited by a separate released script via dual QR decoders (\texttt{zxing-cpp} and OpenCV), pixel-box coverage checks, OCR, XML entity unescaping, and MIME decoding. The auditor shares no redaction code with the pipeline; both use the same two QR decoder libraries. The 18-case stress suite covers five office formats (\texttt{.xlsx}, scanned \texttt{.pdf}, \texttt{.docx}, native \texttt{.pdf}, and legacy \texttt{.doc}). \nolinkurl{ocr_degradation_v1} renders the 54 dev documents of \nolinkurl{synthetic_ch_v1} (527 gold PII entities, 87 Swiss checksum IDs, 109 \texttt{KEEP\_LEGAL} citations) as native text (T0) plus two rendered scan tiers (T1 clean 200 DPI, T2 degraded 150 DPI; 108 pages) processed with Apache-2.0 RapidOCR, to separate upstream OCR corruption from downstream detector misses.
  \item \textbf{Adversarial tabular unit test ($n=200$) and human-verified real Swiss corpora ($n=318$):} 200 synthetic adversarial tables spanning six structural archetypes (775 PII columns) and the four real cohorts of Section~\ref{sec:corpus_methodology}: \nolinkurl{public_real_ch_124}, the held-out \nolinkurl{public_real_ch_150}, \nolinkurl{public_real_tabular_ch_16}, and the private local-only \nolinkurl{private_mixed_pilot_28}.
\end{itemize}

\subsection{Metrics, Statistical Protocol, and Comparator Scope}
\label{sec:stats}

Evaluating redaction by recall alone rewards degenerate over-redaction.
Following an internal preregistration (\nolinkurl{suites/preregistration_v1.json}, committed to git on 26 November 2026 before Gretel-400 was scored), privacy leakage is paired with non-PII readability:
\begin{equation}
  L_d = \frac{|G_d \setminus R_d|}{|G_d|}, \qquad
  U_d = \frac{|R_d \setminus G_d|}{|T_d \setminus G_d|}, \qquad
  \text{Readable}_d = 1 - U_d,
\end{equation}
where $T_d$ is the character index set of document $d$, $G_d \subseteq T_d$ is the union of all gold PII intervals (excluding \texttt{KEEP\_LEGAL}), and $R_d \subseteq T_d$ is the union of raw redacted intervals with zero label-mapping drops.
The preregistered primary endpoint is the doc-macro character leak $\frac{1}{|D|}\sum_d L_d$, and the co-primary utility endpoint is the doc-macro non-gold masking rate $\frac{1}{|D|}\sum_d U_d$; unless noted, readability is reported as its doc-macro complement.
The \emph{entity leak rate} counts gold PII entities $e$ (\texttt{KEEP\_LEGAL} excluded) of which at least one character stays unmasked, pooled over documents:
\begin{equation}
  \text{EntLeak} = \frac{\bigl|\{e \in \textstyle\bigcup_d E_d : e \not\subseteq R_d\}\bigr|}{\bigl|\bigcup_d E_d\bigr|}.
\end{equation}
This criterion is strict: an entity with a single readable character counts as leaked. On the public documents I therefore also report the share of entities \emph{missed entirely}, of which no character is masked.
I also report harmonized character-level $F_2$ (weighting recall twice as heavily as precision) and $F_1$, raw all-PII character recall ($1 - L_{\text{micro}}$), and the \texttt{KEEP\_LEGAL} over-redaction rate (KL-OR, share of legal citations with any masked character). For spreadsheets I also report label-agnostic character scores, in which a masked gold character counts as found whatever label the system assigned.
Because harmonized $F_2$/$F_1$ are label-aware scores evaluated on the harmonized common-label subset whereas raw all-PII recall is label-agnostic over all gold PII spans, the two columns use different denominators (so a detector with high precision and recall on common labels can show a higher harmonized $F_2$ than its raw all-PII recall).

For confirmatory inference on Gretel-400 ($n=400$; 355 documents with gold spans for the doc-macro leak endpoint), Holm-Bonferroni correction ($\alpha=0.05$) \citep{holm1979} controls family-wise error across three preregistered hypotheses (H1--H3) using 10,000-resample null-centered paired cluster bootstrap tests (primary) and 10,000-permutation sign-flip tests (sensitivity).
With 10,000 resamples the smallest attainable $p$ is $1/10{,}001$, so I report such values as $p\le 10^{-4}$.
The H1 non-inferiority margin ($\delta=5$ pp) was fixed in the preregistration after a development-split calibration in which the leak difference was 2.07 pp and the minimum detectable effect 2.48 pp; $\delta$ is about twice that MDE.
H1--H3 compare configurations of the pipeline with each other; every comparison with a third-party baseline in this paper is descriptive.
For export conformance ($n=100$), I report exact one-sided 95\% Clopper-Pearson upper bounds on the failure rate \citep{clopper1934}, the method named in the preregistration.
The frozen result files also store the one-sided Wilson bound \citep{wilson1927} computed at run time (5.86\% for 2/100); the exact bounds reported here are slightly more conservative.
The preregistration fixes how the conformance suite is scored but sets no pass threshold, so 98/100 is a preregistered measurement, not a passed test.
Result files store rates to four decimals and the tables print one, so a printed value can differ from the exact ratio by 0.1 pp.
Baselines are limited to open-source detectors that anyone can re-run from public weights; I do not evaluate third-party proprietary redaction products.

\paragraph{Scores on the held-out cohort.}
For \nolinkurl{public_real_ch_150} the scoring protocol was fixed and hashed before the run.
Precision, recall, and $F_1$ are character scores over the union of all masks of a system, whatever category the system assigned, so they are label-agnostic.
Two scopes are reported. The \emph{core} scope covers person names, contact details, birth dates, IBANs, UIDs, and case identifiers; positions of other annotated PII are removed from its comparison universe, and masks on any other text count against precision. The \emph{all-PII} scope adds addresses, organizations, and other identifiers.
For entities I report how many are found (any overlap), fully masked (all letters and digits covered), incompletely masked (at least one character readable, including a space), and missed entirely (no overlap).
Non-PII masking is the share of characters outside annotated PII that a system masks, and citation preservation is the share of \texttt{KEEP\_LEGAL} characters left readable.
Intervals are 95\% percentile intervals from 10,000 document resamples; they describe sampling variation, not annotation uncertainty.

\section{Experimental Setup and Offline Reference Pipeline}
\label{sec:setup}

All evaluations run offline (\texttt{HF\_HUB\_OFFLINE=1}, \texttt{TRANSFORMERS\_OFFLINE=1}) on one Apple M3 Ultra workstation with 512 GB unified memory.
ONNX and PyTorch NER models run on the CPU; local LLMs run on the Metal GPU through MLX, so latencies compare deployment configurations rather than identical hardware paths.
NER systems use identical chunking (\texttt{max\_chars=1800}, \texttt{overlap=200}) and canonical character-level scoring.

\paragraph{Open-source non-LLM baselines.}
I evaluate six open-source non-LLM configurations: (1) Microsoft Presidio (\texttt{presidio-analyzer} 2.2.366, default recognizers with multilingual spaCy 3.8 pipelines) \citep{presidio2024}; (2) the same Presidio with open Swiss AHV/IBAN/UID checksum recognizers; (3) \nolinkurl{fastino/gliner2-privacy-filter-PII-multi} (1.16 GiB, Apache-2.0) \citep{gliner2_2026}; (4) \nolinkurl{Horizon-Labs/pii-redactor-small} (1.33 GiB) and \texttt{pii-redactor-base} (2.92 GiB, Apache-2.0) \citep{horizon2026}; and (5) standalone \nolinkurl{joelbarmettler/gheim-ch-560m} (int8 ONNX, Apache-2.0) \citep{gheim2026}, the pipeline's primary NER component run alone (configuration \texttt{S3}: stock $O$-logit bias 0, no rules, no guards, no second model).
Standalone GHEIM is reported on Gretel-400, SwissNER-800, the private pilot, the 124 public documents, and the held-out cohort; it was not run on the tabular and OCR suites.
On the held-out cohort all six configurations use the settings of the run on the 124 public documents and were run once, without tuning.

\paragraph{Offline reference pipeline (\texttt{CH-RefStack}).}
To test whether permissively licensed open weights plus deterministic Swiss and forensic modules close the measured gaps without cloud calls or \texttt{CC BY-NC}/AGPL dependencies, Table~\ref{tab:stack} lists the Apache-2.0/MIT/BSD components of the reference pipeline (\texttt{CH-RefStack}), checked by an automated license gate (0 violations across 6 models and 44 Python packages).
Its four layers combine: (1) deterministic Swiss checksum validation (AHV, \texttt{company\_tax\_id} UID, CH/LI IBAN/QR-IBAN, SIX Mod-10 QRR, SN 010130 address blocks), \texttt{KEEP\_LEGAL} guards, and opt-in \texttt{dob\_only\_dates}; (2) calibrated dual-ONNX multilingual NER (\texttt{S6}: \texttt{gheim-ch-560m} at $O$-logit bias $-0.5$ plus \texttt{bardsai/eu-pii-anonimization-multilang}, 0.78 GiB of int8 weights); (3) structure-aware tabular column classification followed by human-in-the-loop column review; and (4) multi-format forensic sanitization (QR-bill redaction, PDF AcroForm and metadata stripping, embedded OOXML image redaction or fail-closed blocking, fail-closed legacy \texttt{.doc} handling), verified after export and recorded in a post-export audit log.
\texttt{CH-RefStack} is closed source. Its third-party components are public, and the scorers and frozen result files are released: per-document outputs for Gretel-400, per-case results for the conformance suite, and aggregates for all other suites.

\paragraph{Engine snapshots.}
Four frozen snapshots of \texttt{CH-RefStack} appear in this paper.
\textbf{v1} (git \texttt{214d794}, tag \texttt{v1.0-paper-freeze}) produced the Gretel-400 hypotheses H1--H3, SwissNER-800, the confirmatory and guard-disabled conformance runs, and the Stage-1 input of every hybrid LLM run.
\textbf{v1.1} (\texttt{75cf8a6}, tag \texttt{v1.1-paper-postfix}) produced only the post-fix conformance rerun.
\textbf{v2} (\texttt{23f18b1}, 29 November 2026) produced the private pilot, synthetic, stress, OCR, and public-cohort results and the \texttt{CH-RefStack} rows of Table~\ref{tab:llm_ladder}.
The public cohorts were collected after this commit and were first scored against the development line.
A rerun of \nolinkurl{public_real_ch_124}, \nolinkurl{public_real_tabular_ch_16}, and the OCR suite on a clean export of \texttt{23f18b1} reproduced every tabular and OCR quality number exactly; on the 124 documents the frozen snapshot gives 18.3\% entity leak and 89.9\% raw recall against 18.8\% and 89.6\% in the first run.
The frozen-snapshot values are reported; both result files are released.
\textbf{v3} (\texttt{9d29954}, 3 December 2026) produced the held-out results of Section~\ref{sec:heldout}.
Relative to v2 it adds a third detector, \nolinkurl{Horizon-Labs/pii-redactor-base}, used for addresses, organizations, and other identifiers; extended handling of legal citations and of names of public authorities; masking of birth and death dates only, by default; and repetition of every confirmed string across the document.
v3 was developed on \nolinkurl{public_real_ch_124}, which is therefore development data for it: under the scoring of the held-out cohort, v3 reaches 85.8\% precision and 95.5\% recall over all PII characters there and misses 25 of 1,456 entities entirely.
The held-out cohort was kept from the pipeline and its development until v3 was frozen and was then run once, with no retry and no change to the pipeline.
The labels v1, v1.1, v2, and v3 name pipeline snapshots, not benchmark releases.

\paragraph{Configuration names.}
Pipeline configurations keep the labels of the preregistration.
\texttt{S6} is the default dual-ONNX configuration described above; \texttt{S0} is an earlier dual-model stack with rules, run without language routing (``unrouted''); \texttt{S2} uses only the compact second model plus rules; \texttt{S3} is standalone GHEIM; and \texttt{S4} is GHEIM plus rules.
The $O$-logit bias is a constant added to the logit of the non-entity class, so a negative value makes the tagger mark more tokens.
LLMs run in two modes: in \texttt{mode\_a} the LLM extracts PII spans from the raw text on its own; in \texttt{mode\_b1} it reads text already masked by a Stage-1 detector and may only add spans.
In tables, n/a means not applicable and n/m not measured.

\begin{table}[!tbp]
\centering
\caption{Third-party components of \texttt{CH-RefStack}; all carry Apache-2.0, MIT, or BSD licenses.}
\label{tab:stack}
\footnotesize
\setlength{\tabcolsep}{4pt}
\begin{tabularx}{\textwidth}{@{}lllL@{}}
\toprule
Subsystem & Component / model & License & Function \\
\midrule
Primary Swiss NER & \texttt{joelbarmettler/gheim-ch-560m} (int8 ONNX) & Apache-2.0 & DE/FR/IT/RM Swiss entities (0.52 GiB) \\
Secondary EU NER & \texttt{bardsai/eu-pii-anonimization-multilang} & Apache-2.0 & Recall-oriented EU PII ensemble (0.26 GiB) \\
Third NER (v3) & \texttt{Horizon-Labs/pii-redactor-base} & Apache-2.0 & Addresses, organizations, other identifiers (quantized ONNX, 0.57 GiB) \\
Optional compact NER & \texttt{onnx-community/multilang-pii-ner-ONNX} & MIT & Lightweight multilingual fallback \\
Offline OCR & \texttt{RapidOCR} (\texttt{rapidocr-onnxruntime}) & Apache-2.0 & Scanned PDF and raster text extraction \\
QR / barcode engine & \texttt{zxing-cpp==3.2.0} + OpenCV & Apache-2.0 & SIX QR-bill detection and audit \\
PDF I/O and render & \texttt{pypdfium2}, \texttt{pypdf}, \texttt{reportlab} & Apache-2.0/BSD & AGPL-free rendering and redaction \\
\bottomrule
\end{tabularx}
\end{table}

\section{Experimental Results and Diagnostic Analysis}
\label{sec:results}

\subsection{Held-Out Evaluation on Newly Collected Public Documents}
\label{sec:heldout}

The v3 snapshot was run once on the 150 documents of \nolinkurl{public_real_ch_150}, and the six open configurations were run on the same texts (Sections~\ref{sec:corpus_methodology} and~\ref{sec:setup}).
The main analysis covers the 80 documents other than court rulings: 24 theses and interviews, 16 Romansh news articles, 10 decisions of administrative and regulatory authorities, 10 municipal council records, 6 commercial-register notices, 6 items of parliamentary business, 4 public tenders, and 4 federal news items (924 core and 1,817 all-PII entities).
Court rulings were also examined; they are not part of the main findings and are reported separately at the end of this section. The split by document kind was made after the run.

\paragraph{Main analysis ($n=80$).}
Table~\ref{tab:heldout_80} gives the results.
\texttt{CH-RefStack} masks 99.1\% of core PII characters (13,690 of 13,808; 95\% interval $[98.8\%, 99.5\%]$) and misses 5 of 924 core entities entirely; 907 of them (98.2\%) are fully masked.
The open configurations mask 65.1--85.6\% of core PII characters and miss 175--411 core entities entirely.
Over all PII types, \texttt{CH-RefStack} reaches 94.2\% recall and 85.2\% $F_1$ ($[82.7\%, 87.5\%]$), against 35.6--70.2\% and 48.3--64.1\%, and leaves 189 of 1,817 entities incompletely masked, against 705 for GLiNER2, the open configuration with the fewest.
The cost is precision. The two mmBERT models are the most precise systems (core 79.7--80.2\% against 64.1\%; all PII 85.7--86.2\% against 77.8\%) and mask 0.8\% of non-PII text against 2.6\%, while finding about half of all PII characters (48.3--50.2\%).
\texttt{CH-RefStack} keeps 86.1\% of legal-citation characters readable, below standalone GHEIM (100.0\%) and mmBERT (94.6--94.9\%).
Its median time per document is 762 ms with three models on the CPU, against 52--67 ms for mmBERT.

By type, \texttt{CH-RefStack} finds all 678 person mentions (671 fully masked) and fully masks all 83 contact details; the best open configuration finds 650 person mentions (mmBERT-base), and default Presidio also masks all 83 contact details.
It finds 141 of 142 case identifiers (open configurations: at most 40), 97 of 100 other identifiers (at most 62), 402 of 412 addresses (at most 309), and 337 of 381 organizations (at most 308).
Birth dates are its weakest core type: it finds 16 of 20, GLiNER2 all 20.

\begin{table}[!tbp]
\centering
\caption{Held-out evaluation, main analysis: the 80 documents of \nolinkurl{public_real_ch_150} other than court rulings (924 core and 1,817 all-PII entities). \texttt{CH-RefStack}: snapshot \texttt{9d29954}, run once. P, R, $F_1$: label-agnostic character scores. Missed: entities with no masked character. Incompl.: entities with at least one readable character. Non-PII: share of non-PII characters masked. Cit.: share of \texttt{KEEP\_LEGAL} characters left readable. Reference: annotated by a frontier language model, verified by the author. Bold: best value per column.}
\label{tab:heldout_80}
\footnotesize
\setlength{\tabcolsep}{2.6pt}
\begin{tabular}{@{}lrrrrrrrrrrrr@{}}
\toprule
 & \multicolumn{4}{c}{Core PII} & \multicolumn{5}{c}{All PII} & & & \\
\cmidrule(lr){2-5}\cmidrule(lr){6-10}
System & \hd{P\\(\%)} & \hd{R\\(\%)} & \hd{F1\\(\%)} & \hd{Missed\\(of 924)} & \hd{P\\(\%)} & \hd{R\\(\%)} & \hd{F1\\(\%)} & \hd{Incompl.\\(of 1,817)} & \hd{Missed\\(of 1,817)} & \hd{Non-PII\\(\%)} & \hd{Cit.\\(\%)} & \hd{ms/\\doc} \\
\midrule
Presidio & 27.5 & 85.6 & 41.7 & 175 & 39.2 & 70.2 & 50.3 & 732 & 508 & 10.5 & 70.0 & 70 \\
Presidio + CH rules & 27.5 & 85.6 & 41.7 & 175 & 39.2 & 70.2 & 50.3 & 732 & 508 & 10.5 & 70.0 & 69 \\
GLiNER2 & 44.7 & 66.9 & 53.6 & 256 & 62.2 & 66.0 & 64.1 & 705 & 580 & 3.9 & 42.7 & 520 \\
mmBERT-small & 79.7 & 65.3 & 71.7 & 248 & 85.7 & 48.3 & 61.7 & 1,047 & 688 & \textbf{0.8} & 94.9 & \textbf{52} \\
mmBERT-base & \textbf{80.2} & 67.6 & 73.4 & 227 & \textbf{86.2} & 50.2 & 63.4 & 1,012 & 629 & \textbf{0.8} & 94.6 & 67 \\
GHEIM standalone & 72.8 & 65.1 & 68.7 & 411 & 75.2 & 35.6 & 48.3 & 1,281 & 1,259 & 1.1 & \textbf{100.0} & 750 \\
\midrule
CH-RefStack & 64.1 & \textbf{99.1} & \textbf{77.8} & \textbf{5} & 77.8 & \textbf{94.2} & \textbf{85.2} & \textbf{189} & \textbf{62} & 2.6 & 86.1 & 762 \\
\bottomrule
\end{tabular}
\end{table}

\paragraph{Review time.}
A timed pilot measured how long a reviewer needs with and without the pipeline's marks, in two tests on complete public documents.
In the first test, ten complete public replies from the archive of the Zurich city council (35 PDF pages, German; eight replies to written questions and two responses to motions) were paired by type, length, and a preliminary count of identifiers; within each pair one document was marked from an empty text and the other started from the marks of the v3 snapshot. The allocation, the measures, and a checklist of identifiers were fixed before the pipeline ran on these texts.
The reviewer was the author, and time is the review time recorded by Label Studio up to submission; inference, import, and export are not included.
Marking five documents by hand took 17 min 17 s (5,687 words) and reviewing five with the pipeline's marks 6 min 41 s (5,550 words): a mean of 207 s against 80 s per document, 61.3\% less, with the assisted document faster in all five pairs. Per 1,000 characters the reduction is 60.1\% (23.8 s against 9.5 s), and leaving out any one pair gives 56--65\%.
Of the 244 marks suggested, 229 were kept unchanged, 7 changed, and 8 removed; 17 were added.
Against the checklist, which is partial, the manual arm left 53 of 186 identifiers entirely unmarked and the assisted arm 7 of 185, and 68.8\% against 89.7\% of the identifiers were fully covered; all screened person names were covered in both arms (34 of 34 and 36 of 36).
The second test repeated the design on ten complete German documents of five other kinds (48 PDF pages; one pair each of board appointments, procurement awards, statistical releases with contact details, grant proposals for associations, and municipal property or finance proposals, taken from the published executive decisions of the Canton of Zurich, the Federal Statistical Office, and the Zurich city archive).
After the first test was known and before the second ran, it was fixed that the second test is reported alone and pooled with the first, with every pair weighted equally.
By hand the five documents took 31 min 0 s (6,685 words) and with marks 15 min 22 s (6,804 words): a mean of 372 s against 184 s per document, 50.4\% less, again with the assisted document faster in all five pairs (49.6\% per 1,000 characters; 38.5--56.1\% leaving out any one pair).
The reviewer rejected far more marks than in the first test: of 493 suggested, 252 were kept unchanged, 29 changed, and 212 removed; 35 were added.
Against the partial checklist, the manual arm left 48 of 197 identifiers entirely unmarked and the assisted arm 12 of 191.
Pooled over both tests (20 documents, 83 PDF pages, 24,726 words, ten pairs), the mean is 290 s by hand against 132 s with marks, 54.3\% less (53.3\% per 1,000 characters; 47.9--58.2\% leaving out any one pair), with the assisted document faster in all ten pairs, and 101 of 383 against 19 of 376 checklist identifiers left entirely unmarked.
Two circumstances weaken the second test. The reviewer saw interim results after eight of its ten submissions and completed the remaining two documents afterwards; leaving out the two pairs these belong to gives 35.2\% for the second test (three pairs) and 49.0\% pooled (eight pairs). One assisted document was submitted after 20 s with every suggested mark unchanged, and the records cannot show how closely unmarked text was read.
A preceding pilot on ten short federal news texts (about 580 characters each) showed no saving: mean review time was 16 s by hand and 22 s with marks, with the direction depending on one pair.
The pilot has one reviewer, who is the author, and ten pairs of German administrative texts, and the two arms were not corrected to a common quality level, so it does not establish a general time reduction at equal accuracy.

\paragraph{Court rulings ($n=70$).}
On the 70 court rulings (526 core and 765 all-PII entities; Table~\ref{tab:heldout_courts}) every system scores lower.
\texttt{CH-RefStack} masks 92.9\% of core PII characters and misses 27 core entities entirely, against 56.1--73.8\% and 127--258 for the open configurations; over all PII types its recall is 83.8\% against 48.6--68.0\%, and it misses 119 of 765 entities entirely against 253--450.
Its precision falls to 37.5\% (core) and 46.5\% (all PII), below mmBERT-base (66.6\% and 73.5\%), which also has the higher $F_1$ here (70.0\% and 68.4\% against 53.4\% and 59.8\%).
Of the non-PII characters that \texttt{CH-RefStack} masks in court rulings, about half lie in legal citations and names of authorities.
The protocol fixed before the run named core precision and $F_1$ over all 150 documents as the primary comparison. Over all 150, \texttt{CH-RefStack} has 97.2\% core recall, 52.8\% core precision, and 68.4\% core $F_1$, against 69.5\%, 75.1\%, and 72.2\% for mmBERT-base; its all-PII $F_1$ is 77.3\% against 43.4--64.9\% for the open configurations (Appendix Table~\ref{tab:heldout_150}).

\begin{table}[!tbp]
\centering
\caption{Held-out evaluation, court rulings: the 70 federal and cantonal rulings of \nolinkurl{public_real_ch_150} (526 core and 765 all-PII entities). Columns as in Table~\ref{tab:heldout_80}.}
\label{tab:heldout_courts}
\footnotesize
\setlength{\tabcolsep}{2.6pt}
\begin{tabular}{@{}lrrrrrrrrrrrr@{}}
\toprule
 & \multicolumn{4}{c}{Core PII} & \multicolumn{5}{c}{All PII} & & & \\
\cmidrule(lr){2-5}\cmidrule(lr){6-10}
System & \hd{P\\(\%)} & \hd{R\\(\%)} & \hd{F1\\(\%)} & \hd{Missed\\(of 526)} & \hd{P\\(\%)} & \hd{R\\(\%)} & \hd{F1\\(\%)} & \hd{Incompl.\\(of 765)} & \hd{Missed\\(of 765)} & \hd{Non-PII\\(\%)} & \hd{Cit.\\(\%)} & \hd{ms/\\doc} \\
\midrule
Presidio & 20.9 & 72.6 & 32.5 & 162 & 26.3 & 61.2 & 36.8 & 347 & 263 & 5.0 & 76.5 & 82 \\
Presidio + CH rules & 20.9 & 72.6 & 32.5 & 162 & 26.3 & 61.2 & 36.8 & 347 & 263 & 5.0 & 76.5 & 82 \\
GLiNER2 & 14.7 & 68.0 & 24.1 & 180 & 21.6 & 68.0 & 32.8 & 335 & 269 & 7.1 & 57.5 & 632 \\
mmBERT-small & 64.6 & 70.0 & 67.2 & 155 & 72.0 & 61.4 & 66.3 & 414 & 287 & \textbf{0.7} & 95.5 & \textbf{70} \\
mmBERT-base & \textbf{66.6} & 73.8 & \textbf{70.0} & 127 & \textbf{73.5} & 64.0 & \textbf{68.4} & 392 & 253 & \textbf{0.7} & 95.6 & 87 \\
GHEIM standalone & 22.1 & 56.1 & 31.7 & 258 & 28.3 & 48.6 & 35.8 & 472 & 450 & 3.6 & \textbf{99.2} & 898 \\
\midrule
CH-RefStack & 37.5 & \textbf{92.9} & 53.4 & \textbf{27} & 46.5 & \textbf{83.8} & 59.8 & \textbf{155} & \textbf{119} & 2.8 & 88.1 & 1,024 \\
\bottomrule
\end{tabular}
\end{table}

\subsection{Swiss Identifier Blindness, Legal Erasure, and Synthetic-to-Real Gaps}
\label{sec:swiss_eval}

\begin{figure}[!tbp]
\centering
\includegraphics[width=\textwidth]{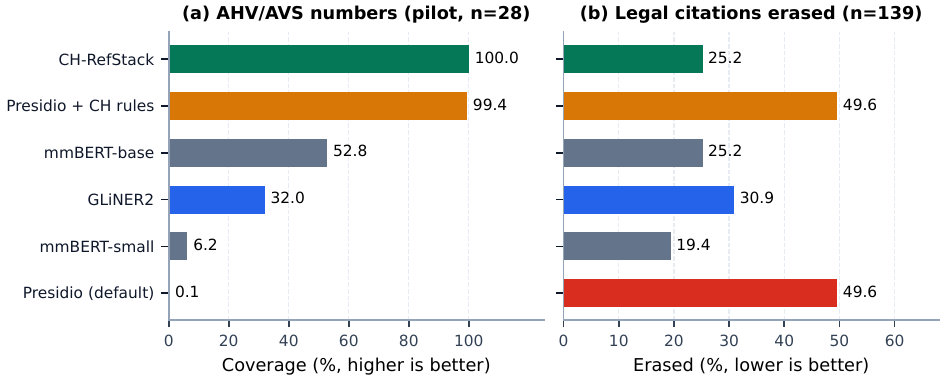}
\caption{Private Swiss pilot ($n=28$, aggregates only): (a) character coverage of checksum-verified AHV/AVS numbers (higher is better; \texttt{CH-RefStack} leaves 0 of 101 unique AHV values exposed across prose and tables); (b) over-redaction of protected statutory and court citations (\texttt{KEEP\_LEGAL}, $n=139$ citations, lower is better).}
\label{fig:ahv_legal}
\end{figure}

Figure~\ref{fig:ahv_legal} and Table~\ref{tab:real_pilot} show large gaps among generic open-source PII detectors on the private mixed-format pilot ($n=28$: 19 prose documents, 9 ERP/clinical spreadsheets).
Coverage figures below are character coverage of gold spans; counts of the form $k/n$ are unique identifier values.

Default Microsoft Presidio covers 0.1\% of AHV-number characters and 0.0\% of UID characters (101 surrogate AHV values, 98 of them in spreadsheets, and 2 UID values) while erasing 49.6\% (69/139) of statutory and court citations.
Adding open Swiss checksum recognizers raises AHV coverage to 99.4\%, yet leaves \texttt{KEEP\_LEGAL} erasure unchanged at 49.6\% and raw recall at 68.4\%.
Generic neural detectors also miss Swiss national identifiers: GLiNER2 covers 32.0\% of AHV and 20.0\% of UID characters while erasing 30.9\% of citations; mmBERT-small covers 6.2\% of AHV characters despite 80.2\% F2 on Gretel-400 (Table~\ref{tab:gretel}), a gap consistent with overlap between its training data and Gretel-style synthetic templates that cannot be verified directly; and mmBERT-base covers none of the characters of the pilot's single IBAN.

On the same pilot, \texttt{CH-RefStack} covers 100.0\% of AHV characters and leaves 0 of 101 unique AHV values (0/3 in prose, 0/98 in tables), 0/1 IBAN, and 0/2 UID values exposed.
It does not lead on every metric: it still erases 25.2\% of legal citations (mmBERT-small: 19.4\%), and GLiNER2's entity leak over all 28 flattened documents (25.3\%) is slightly below \texttt{CH-RefStack}'s on the 19 prose documents (26.1\%).
Standalone GHEIM, the pipeline's primary NER component run without rules, bias calibration, or the second model, reaches 36.2\% raw recall and 66.0\% entity leak on the 28 flattened files, covers 21.5\% of AHV characters, and erases none of the 139 citations.
Activating opt-in \texttt{dob\_only\_dates} exempts 233 routine non-birth dates, raising real-prose F2 by $+4.5$ pp (95\% CI $[+2.7, +6.8]$ pp) to 70.1\% and doc-macro readability from 90.0\% to 92.4\% with zero added DOB leaks.
On the dev synthetic suites, which were used during development, \texttt{CH-RefStack} reaches 98.5\% F2 (99.6\% raw recall, 95.8\% doc-macro / 96.0\% micro readable, 0/109 \texttt{KEEP\_LEGAL} errors, 45.8 ms/doc) on \nolinkurl{synthetic_ch_v1} ($n=54$) and 98.6\% F2 (100.0\% raw recall, 97.4\% readable, 0/40 \texttt{KEEP\_LEGAL} errors, 41.3 ms/doc) on \nolinkurl{adversarial_hard_prose_ch_v1} ($n=30$).

\begin{table}[!tbp]
\centering
\caption{Private Swiss pilot (aggregates only). Open baselines run flat text over all 28 documents; \texttt{CH-RefStack} (v2) separates prose ($n=19$) and spreadsheets ($n=9$), so row groups use different cohorts and are not directly comparable. Readability is doc-macro throughout. Bold: best value per column among the systems scored on all 28 files.}
\label{tab:real_pilot}
\footnotesize
\setlength{\tabcolsep}{4pt}
\begin{tabular}{@{}lrrrrrrrr@{}}
\toprule
System & $n$ & \hd{F2\\(\%)} & \hd{F1\\(\%)} & \hd{Raw rec.\\(\%)} & \hd{Ent. leak\\(\%)} & \hd{Readable\\(\%)} & \hd{KL-OR\\(\%)} & \hd{AHV cov.\\(\%)} \\
\midrule
Presidio & 28 & 53.0 & 51.0 & 62.8 & 52.4 & 87.9 & 49.6 & 0.1 \\
Presidio + CH rules & 28 & 57.7 & 54.5 & 68.4 & 48.0 & 87.8 & 49.6 & \textbf{99.4} \\
GLiNER2 & 28 & 69.5 & 62.5 & \textbf{79.8} & \textbf{25.3} & 90.5 & 30.9 & 32.0 \\
mmBERT-small & 28 & \textbf{69.6} & \textbf{72.8} & 69.0 & 45.8 & \textbf{97.5} & 19.4 & 6.2 \\
mmBERT-base & 28 & 66.5 & 68.2 & 70.0 & 46.0 & 97.2 & 25.2 & 52.8 \\
GHEIM standalone & 28 & 38.6 & 46.5 & 36.2 & 66.0 & 96.9 & \textbf{0.0} & 21.5 \\
\midrule
CH-RefStack prose (default) & 19 & 65.7 & 53.9 & 85.8 & 26.1 & 90.0 & 25.2 & 100.0 \\
CH-RefStack prose (\texttt{dob\_only}) & 19 & 70.1 & 62.0 & 85.8 & 26.1 & 92.4 & 25.2 & 100.0 \\
CH-RefStack tables (struct.) & 9 & 76.7 & 70.7 & 86.3 & 24.6 & 65.4 & n/a & 100.0 \\
\bottomrule
\end{tabular}
\end{table}

\begin{figure}[!tbp]
\centering
\includegraphics[width=\textwidth]{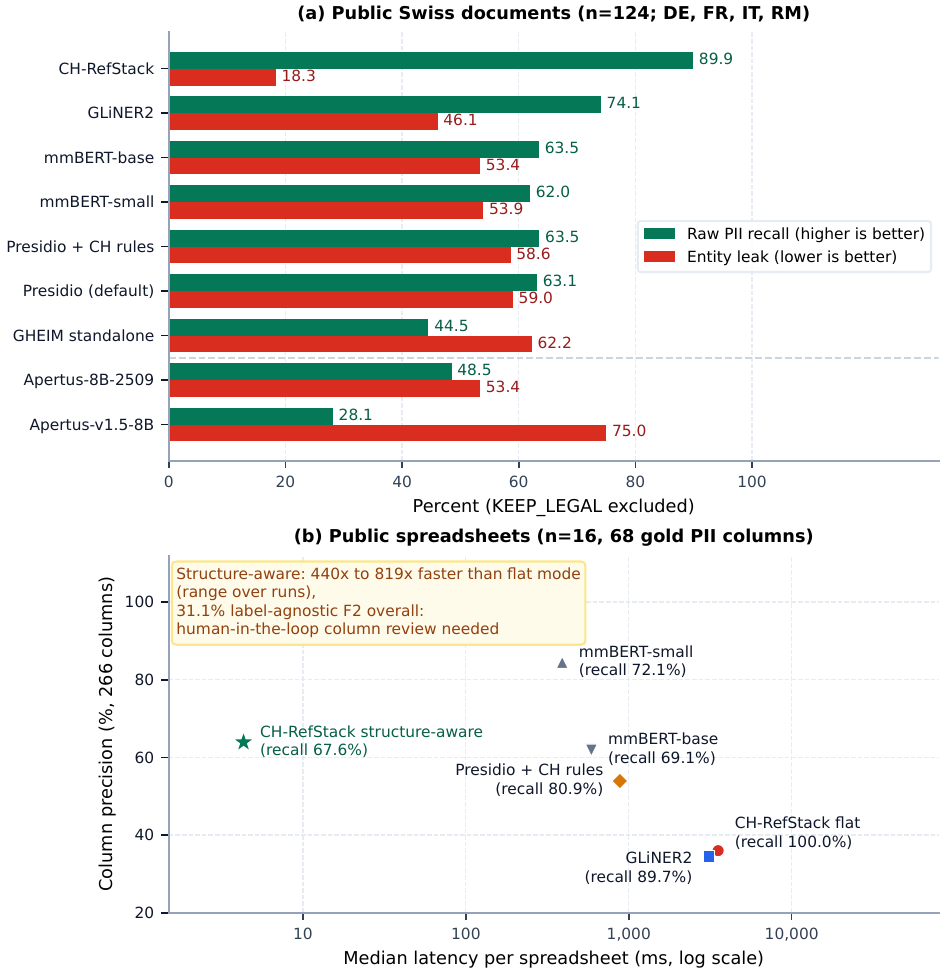}
\caption{Public real Swiss evaluation ($n=140$ files). (a) Four-language official notices, forms, and scans collected after the snapshot freeze (\nolinkurl{public_real_ch_124}, $n=124$): \texttt{CH-RefStack} leaks 18.3\% of entities against 46.1--75.0\% for open non-LLM baselines and \texttt{Apertus} 8B models. (b) Public Swiss spreadsheets (\nolinkurl{public_real_tabular_ch_16}, $n=16$, 266 columns): structure-aware \texttt{CH-RefStack} runs 819$\times$ faster than its flat dual-ONNX mode in the stored run (440--490$\times$ in three repeat runs) with 97.6\% column precision on PII directories, but reaches only 67.6\% column recall and 31.1\% label-agnostic F2 overall, so column decisions need human-in-the-loop column review.}
\label{fig:public_real_124}
\end{figure}

\paragraph{Official Swiss documents collected after the snapshot freeze (\nolinkurl{public_real_ch_124}, $n=124$).}
To test generalization to real official documents, I evaluate the seven offline non-LLM systems alongside \texttt{Apertus-8B-Instruct-2509} and \texttt{Apertus-v1.5-8B} (8-bit MLX, Apache-2.0) on \nolinkurl{public_real_ch_124} (Table~\ref{tab:public_real_124}, Figure~\ref{fig:public_real_124}a).
All \texttt{CH-RefStack} numbers come from the v2 snapshot \texttt{23f18b1}, committed before the first of these documents was collected, so no pipeline change made after seeing them enters the result (Section~\ref{sec:setup}).
\texttt{CH-RefStack} has the highest $F_2$ (70.1\% overall; 74.2\% on the 68 PII-dense SHAB/SIMAP filings, where GLiNER2 reaches 70.5\%), the highest raw all-PII character recall (89.9\% vs.\ 74.1\% for GLiNER2, 62.0--63.5\% for Presidio and mmBERT, and 44.5\% for standalone GHEIM), and the lowest entity leak (18.3\%), 2.5--3.4$\times$ lower than every open non-LLM baseline (46.1--62.2\%).
It misses 10.0\% of entities entirely, against 26.8--58.7\% for the open non-LLM baselines and 52.8--74.5\% for the two \texttt{Apertus} models.
Its doc-macro raw recall (95\% bootstrap CI $[84.6\%, 90.7\%]$; doc-macro values weigh every document equally and therefore differ from the micro values in Table~\ref{tab:public_real_124}) does not overlap that of any other system: GLiNER2 ($[61.1\%, 71.0\%]$), Presidio ($[55.5\%, 64.0\%]$), Presidio with Swiss rules ($[55.8\%, 64.3\%]$), mmBERT-small ($[47.6\%, 57.7\%]$), mmBERT-base ($[49.4\%, 60.1\%]$), standalone GHEIM ($[32.8\%, 42.4\%]$), \texttt{Apertus-8B-2509} ($[42.3\%, 53.6\%]$), or \texttt{Apertus-v1.5-8B} ($[23.6\%, 31.5\%]$).

Table~\ref{tab:per_type_124} breaks recall down by PII type.
\texttt{CH-RefStack} covers 98.5\% of \texttt{PER} and 99.1\% of \texttt{CONTACT} characters and 100.0\% of \texttt{DOB}, \texttt{CH\_IBAN}, \texttt{CH\_UID}, and \texttt{MED\_CASE\_ID} characters.
Its recall is lower on \texttt{ADDR\_PLZ} (90.3\%), \texttt{ORG} (84.4\%), and \texttt{OTHER\_ID} (65.5\%), and these three types account for all 146 entities it misses entirely (46 addresses, 38 organizations, 62 other identifiers).
No person name, contact detail, birth date, IBAN, UID, or case identifier is missed entirely; 10 of 145 person names and 6 of 137 contact details stay partly readable.
It has the highest recall, alone or tied, on seven of the nine types; default Presidio is ahead on \texttt{CONTACT} (99.6\%) and GLiNER2 on \texttt{ORG} (84.6\%).
Every other system covers less than 13\% of at least one type, which aggregate $F_1$ hides: the mmBERT models, which have the highest $F_1$, cover 0.0--1.2\% of birth dates and 17.8--20.1\% of organizations, and GLiNER2 covers 1.0\% of case identifiers and 35.8\% of UIDs.

\begin{table}[!tbp]
\centering
\caption{Public Swiss documents collected after the v2 snapshot freeze (\nolinkurl{public_real_ch_124}, $n=124$: 48 DE, 41 FR, 29 IT, 6 RM; 1,456 PII spans and 987 \texttt{KEEP\_LEGAL} citations). \texttt{CH-RefStack}: snapshot \texttt{23f18b1}. Raw recall excludes \texttt{KEEP\_LEGAL} from the PII denominator. Ent.\ leak: entities with at least one readable character; missed: entities with no masked character. RM: Romansh subset ($n=6$); scan: zero-text-layer PDFs ($n=3$). Gold labels: manual annotation by the author, cross-checked against two cloud LLMs. Bold: best value per column.}
\label{tab:public_real_124}
\footnotesize
\setlength{\tabcolsep}{2.5pt}
\begin{tabular}{@{}lrrrrrrrrrr@{}}
\toprule
System & \hd{F2\\(\%)} & \hd{F1\\(\%)} & \hd{Raw\\rec. (\%)} & \hd{Ent.\\leak (\%)} & \hd{Missed\\(\%)} & \hd{Read-\\able (\%)} & \hd{KL-OR\\(\%)} & \hd{RM\\rec. (\%)} & \hd{Scan\\rec. (\%)} & \hd{ms/\\doc} \\
\midrule
Presidio & 45.3 & 38.8 & 63.1 & 59.0 & 29.9 & 88.3 & 53.4 & 67.5 & 54.5 & 31.3 \\
Presidio + CH rules & 46.2 & 39.5 & 63.5 & 58.6 & 29.5 & 88.3 & 53.4 & 67.5 & 54.5 & 31.5 \\
GLiNER2 & 66.6 & 60.3 & 74.1 & 46.1 & 26.8 & 93.0 & 56.4 & 65.4 & 61.6 & 223.5 \\
mmBERT-small & 59.5 & 65.7 & 62.0 & 53.9 & 31.0 & \textbf{99.0} & 14.3 & 55.6 & 50.9 & \textbf{28.4} \\
mmBERT-base & 60.9 & \textbf{66.6} & 63.5 & 53.4 & 28.8 & 98.9 & 16.1 & 66.9 & 56.7 & 33.6 \\
GHEIM standalone & 42.3 & 47.7 & 44.5 & 62.2 & 58.7 & 97.3 & \textbf{1.8} & 45.6 & 51.7 & 421.6 \\
\midrule
Apertus-8B-2509 & 30.7 & 23.0 & 48.5 & 53.4 & 52.8 & 79.8 & 28.0 & 45.9 & 28.7 & 5208.4 \\
Apertus-v1.5-8B & 29.9 & 38.3 & 28.1 & 75.0 & 74.5 & 98.8 & 2.8 & 20.7 & 9.7 & 1857.0 \\
\midrule
CH-RefStack & \textbf{70.1} & 59.2 & \textbf{89.9} & \textbf{18.3} & \textbf{10.0} & 89.9 & 43.3 & \textbf{82.5} & \textbf{90.3} & 168.4 \\
\bottomrule
\end{tabular}
\end{table}

\begin{table}[!tbp]
\centering
\caption{Character recall by PII type on \nolinkurl{public_real_ch_124} (\%; same runs as Table~\ref{tab:public_real_124}). $n$: gold entities of the type. Bold: best value per column.}
\label{tab:per_type_124}
\footnotesize
\setlength{\tabcolsep}{3pt}
\begin{tabular}{@{}lrrrrrrrrr@{}}
\toprule
System & \hd{PER} & \hd{CON-\\TACT} & \hd{DOB} & \hd{CH\_\\IBAN} & \hd{CH\_\\UID} & \hd{MED\_\\CASE\_ID} & \hd{ADDR\_\\PLZ} & \hd{ORG} & \hd{OTHER\_\\ID} \\
$n$ & 145 & 137 & 44 & 15 & 19 & 68 & 565 & 268 & 195 \\
\midrule
Presidio & 86.0 & \textbf{99.6} & 97.2 & 87.9 & 62.8 & 9.3 & 57.3 & 64.7 & 9.6 \\
Presidio + CH rules & 86.0 & \textbf{99.6} & 97.2 & 87.9 & 93.5 & 9.3 & 57.3 & 64.7 & 9.6 \\
GLiNER2 & 88.9 & 73.0 & \textbf{100.0} & \textbf{100.0} & 35.8 & 1.0 & 80.1 & \textbf{84.6} & 15.2 \\
mmBERT-small & 94.9 & 50.8 & 0.0 & 54.2 & \textbf{100.0} & 74.1 & 87.4 & 17.8 & 37.3 \\
mmBERT-base & 96.6 & 67.8 & 1.2 & 40.9 & 99.3 & 72.1 & 87.3 & 20.1 & 25.5 \\
GHEIM standalone & 65.3 & 92.8 & 90.0 & 58.4 & \textbf{100.0} & 0.0 & 57.3 & 0.4 & 6.4 \\
\midrule
Apertus-8B-2509 & 57.6 & 53.6 & 61.1 & \textbf{100.0} & 78.2 & 12.5 & 55.1 & 32.1 & 40.2 \\
Apertus-v1.5-8B & 60.0 & 40.3 & 68.7 & 19.8 & 46.1 & 3.1 & 24.2 & 22.6 & 1.9 \\
\midrule
CH-RefStack & \textbf{98.5} & 99.1 & \textbf{100.0} & \textbf{100.0} & \textbf{100.0} & \textbf{100.0} & \textbf{90.3} & 84.4 & \textbf{65.5} \\
\bottomrule
\end{tabular}
\end{table}

The standalone GHEIM row shows what the pipeline adds to its primary component on these documents, and at what price.
Raw recall doubles (44.5\% to 89.9\%) and entity leak falls from 62.2\% to 18.3\%, while precision falls from 60.6\% to 47.1\%, readability from 97.3\% to 89.9\%, and legal-citation erasure rises from 1.8\% to 43.3\%.
The pipeline's over-redaction therefore comes from its own rule layer, bias calibration, and second model, not from GHEIM.
Part of GHEIM's recall gap is a schema effect: it emits no organization label (0.4\% \texttt{ORG} coverage), and \texttt{ORG} accounts for 268 of the 1,456 PII spans.

The two \texttt{Apertus} checkpoints show a generational trade-off, and in this setup neither replaces a compact encoder for first-pass detection.
Both are community 8-bit MLX conversions run without constrained decoding and with a smaller output budget than the general LLM ladder (Section~\ref{sec:llm_ladder}), so the numbers describe this setup, not a ceiling for the models.
\texttt{Apertus-8B-Instruct-2509} covers 100.0\% of \texttt{CH\_IBAN} and 78.2\% of \texttt{CH\_UID} characters with 48.5\% raw recall (45.9\% on Romansh), yet emits overly broad spans that pull $F_1$ to 23.0\%, readability to 79.8\%, and entity leak to 53.4\% at 5.2 s/doc, with 11.1\% of its 144 output chunks failing JSON parsing.
\texttt{Apertus-v1.5-8B} runs at 1.86 s/doc, lifts $F_1$ to 38.3\%, fails JSON parsing on 0.7\% of chunks, and has the second-lowest \texttt{KEEP\_LEGAL} over-redaction (2.8\%, after standalone GHEIM's 1.8\%; 98.8\% readability), but leaves 75.0\% of PII entities unredacted (28.1\% raw recall, 20.7\% on Romansh, 9.7\% on scans, 19.8\% \texttt{CH\_IBAN}).

On the 6 Romansh notices, default Presidio drops to 19.1\% $F_1$ and 73.6\% readability; \texttt{CH-RefStack} reaches 82.5\% raw recall, 55.7\% $F_1$, and 94.8\% readability, but mmBERT-base has the best Romansh $F_1$ (69.0\%), and \texttt{CH-RefStack}'s Romansh \texttt{KEEP\_LEGAL} over-redaction (61.4\%) equals Presidio's.
On the three zero-text-layer PDFs routed through RapidOCR, \texttt{CH-RefStack} keeps 90.3\% raw recall and 17.6\% entity leak, while open baselines leak 44.1--58.8\% of entities.
On precision and utility \texttt{CH-RefStack} is weaker: its $F_1$ (59.2\%, precision 47.1\%) is below mmBERT-small (65.7\%), mmBERT-base (66.6\%), and GLiNER2 (60.3\%), and its readability (89.9\%) and \texttt{KEEP\_LEGAL} over-redaction (43.3\% overall; 37.3\% on the 38 legal controls) trail mmBERT-base (98.9\% readability, 16.1\% KL-OR).
Of the 18,157 non-PII characters \texttt{CH-RefStack} masks, 55.0\% lie inside legal citations, 21.4\% are dates other than birth dates outside citations, and 23.6\% are other text, for which manual inspection points to unseen federal and cantonal authority names outside static keep-lists and repeated SHAB header labels.
In a secondary run of the same snapshot with date masking restricted to birth dates (\texttt{dob\_only\_dates}; run after the default results were known and therefore exploratory), precision rises from 47.1\% to 53.6\%, $F_1$ from 59.2\% to 64.1\%, $F_2$ from 70.1\% to 72.7\%, and readability from 89.9\% to 92.2\%.
Entity leak rises from 18.3\% to 19.1\%, because 3 of 44 birth dates and 8 \texttt{OTHER\_ID} entities that contain dates are then left readable, and legal-citation erasure stays at 42.0\%.
Citations, not dates, are therefore the main source of over-redaction.

\subsection{Preregistered Confirmatory Evaluation on Gretel-400 and SwissNER-800}
\label{sec:gretel}

Table~\ref{tab:gretel} summarizes the preregistered single-shot evaluation on \nolinkurl{gretel_finance_heldout_400} ($n=400$, DE/FR/IT/EN) with the v1 snapshot.
All three preregistered hypotheses reject $H_0$ after Holm-Bonferroni correction ($\alpha=0.05$):
\textbf{H1} (\texttt{S6} vs.\ legacy unrouted dual stack \texttt{S0}, conjunctive non-inferiority within $\delta=5$ pp on the primary leak endpoint and superiority on non-gold masking): \texttt{S6} leaks $+2.13$ pp more than \texttt{S0} (95\% CI $[-0.16, +4.46]$ pp, inside the margin; $p_{\text{boot}}=0.0067$, sign-flip $p=0.0091$) and masks $2.61$ pp less non-PII text (95\% CI $[-3.55, -1.77]$ pp, $p_{\text{boot}}\le 10^{-4}$; Holm-adjusted $p=0.0067$);
\textbf{H2} (\texttt{S6} vs.\ compact \texttt{S2}): macro leak lower by $10.43$ pp (95\% CI $[-12.41, -8.58]$ pp, raw $p\le 10^{-4}$, Holm-adjusted $p\le 3\times10^{-4}$);
\textbf{H3} (\texttt{S6} vs.\ standalone GHEIM \texttt{S3}): macro leak lower by $27.77$ pp (95\% CI $[-30.99, -24.57]$ pp, raw $p\le 10^{-4}$, Holm-adjusted $p\le 3\times10^{-4}$).
On the preregistered primary endpoint, \texttt{S0} leaks least (16.8\% doc-macro character leak) and \texttt{S6} is non-inferior (18.9\%); \texttt{S0} also has the highest raw recall (84.9\% vs.\ 83.6\%).
\texttt{S6} has the lowest micro entity leak (23.6\%, vs.\ 27.7\% for \texttt{S0}, 29.3\% for the exploratory Inkling-2-Mini run, and 34.8--54.9\% for the other systems), whereas mmBERT and Inkling-2-Mini reach higher $F_1$/$F_2$ (up to 82.1\% $F_2$) and mmBERT leaks 52.5--54.9\% of entities.
On exploratory \texttt{SwissNER-800} (DE/FR/IT/RM, PER only), \texttt{S6} reaches 96.6\% PER recall but only 38.7\% precision (55.2\% $F_1$; 3.0\% micro character leak; median 47.1 ms/doc), below standalone GHEIM (64.1\% $F_1$ at 58.5\% recall) and every neural baseline (Section~\ref{sec:lang_equity}).

\begin{table}[!tbp]
\centering
\caption{Preregistered confirmatory evaluation on \nolinkurl{gretel_finance_heldout_400} ($n=400$, DE/FR/IT/EN; v1 snapshot). Macro leak is the preregistered primary endpoint (doc-macro character leak over the 355 gold-bearing documents); readability is doc-macro over all 400. \dag{}Possible Gretel training-distribution overlap (contrast Table~\ref{tab:real_pilot}). \ddag{}Exploratory local LLM run (\texttt{mode\_a}), not part of H1--H3. The two Presidio rows differ only in latency: the checksum recognizers change no score on this suite. Bold: best value per column.}
\label{tab:gretel}
\footnotesize
\setlength{\tabcolsep}{4pt}
\begin{tabular}{@{}lrrrrrrr@{}}
\toprule
System & \hd{F2\\(\%)} & \hd{F1\\(\%)} & \hd{Raw rec.\\(\%)} & \hd{Ent. leak\\(\%)} & \hd{Macro leak\\(\%, primary)} & \hd{Readable\\(\%)} & \hd{ms/\\doc} \\
\midrule
Presidio & 44.2 & 36.3 & 63.9 & 50.4 & 37.3 & 89.4 & 16.5 \\
Presidio + CH rules & 44.2 & 36.3 & 63.9 & 50.4 & 37.3 & 89.4 & 17.4 \\
GLiNER2 & 75.6 & 72.2 & 78.1 & 35.2 & 23.9 & 96.0 & 145.4 \\
mmBERT-small\,\dag & 80.2 & 77.7 & 62.2 & 54.9 & 41.2 & 98.3 & \textbf{14.8} \\
mmBERT-base\,\dag & 80.9 & \textbf{78.5} & 64.7 & 52.5 & 39.2 & \textbf{98.4} & 18.3 \\
Inkling-2-Mini (bf16)\,\ddag & \textbf{82.1} & 76.5 & 77.2 & 29.3 & 23.6 & 96.8 & n/m \\
\midrule
S3: GHEIM only (bias 0) & 64.9 & 65.8 & 53.0 & 54.0 & 46.7 & 97.8 & 196.9 \\
S2: bardsai + rules & 65.9 & 62.2 & 74.3 & 34.8 & 29.3 & 94.7 & 65.3 \\
S4: GHEIM + rules & 73.4 & 68.8 & 65.7 & 41.7 & 36.9 & 96.3 & 202.1 \\
S0: legacy unrouted dual & 65.9 & 56.2 & \textbf{84.9} & 27.7 & \textbf{16.8} & 91.6 & 276.9 \\
S6: CH-RefStack default & 72.7 & 65.9 & 83.6 & \textbf{23.6} & 18.9 & 94.3 & 204.7 \\
\bottomrule
\end{tabular}
\end{table}

\subsection{Multi-Format Forensic Conformance ($n=100$) and Five-Format Stress ($n=18$)}
\label{sec:conformance}

\begin{figure}[!tbp]
\centering
\includegraphics[width=\textwidth]{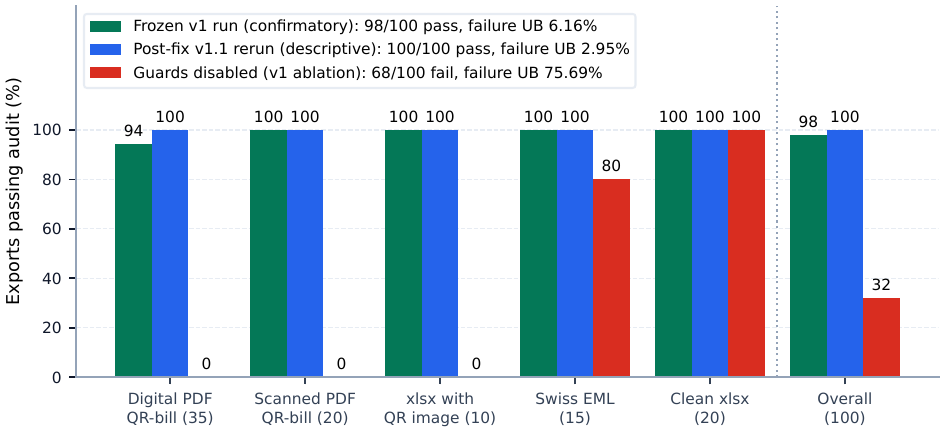}
\caption{100-file multi-format export conformance, audited by the separate export auditor via dual QR decoders (\texttt{zxing-cpp} and OpenCV), OCR, XML entity unescaping, and MIME decoding. The frozen confirmatory run (v1) passes 98/100; the post-fix v1.1 rerun (descriptive) passes 100/100; the guard-disabled ablation fails 68/100. Upper bounds are exact one-sided 95\% bounds on the failure rate.}
\label{fig:conformance}
\end{figure}

Figure~\ref{fig:conformance} summarizes the preregistered 100-file synthetic multi-format export benchmark (\nolinkurl{swiss_conformance_export_v1_heldout}).
\textbf{Confirmatory run (frozen v1 snapshot).} \texttt{CH-RefStack} passes 98/100 exports: 88 sanitized exports pass the separate audit, 10 \texttt{.xlsx} files with embedded QR images are refused fail-closed (\texttt{BLOCKED\_UNSUPPORTED}, the expected outcome, counted as passes), and 2 digital QR-bill PDFs fail the QR box and decoder check (failure rate 2/100, exact one-sided 95\% upper bound 6.16\%; 2/90 on sanitized exports, upper bound 6.83\%).
\textbf{Guard-disabled ablation (same v1 snapshot).} With QR and embedded-media guards disabled (\texttt{legacy\_no\_qr\_no\_media\_guard}), 68/100 exports fail (exact one-sided 95\% upper bound on the failure rate 75.69\%): 35/35 digital and 20/20 scanned QR-bill PDFs, 10/10 workbooks with embedded QR images (sanitized instead of refused, \texttt{outcome\_mismatch\_count}$\,=10$), and 3/15 Swiss EML files, while 20/20 clean workbooks pass.
\textbf{Post-fix descriptive rerun (v1.1 snapshot, not preregistered).} After fixing the QR-bill box handling, the v1.1 snapshot passes 100/100 of the same exports in both fail-closed block mode and embedded-image redaction mode (exact one-sided 95\% Clopper-Pearson upper failure bound 2.95\%); the 10 embedded-QR workbooks are again refusals in block mode. Because the fix was developed against these files, the rerun is not held-out evidence.

The 18-case five-format stress suite (a development and regression suite) spans 6 \texttt{.xlsx} workbooks (headerless blocks, transposed key-value tables, merged two-row headers, free-text \texttt{Bemerkungen}, and embedded QR redact/block), 3 scanned PDFs (shadowed and 90-degree rotated QR-bills plus noisy OCR forms), 4 \texttt{.docx} files (transposed and paired tables, SN 010130 letters with QRR, and embedded QR redact/block), 2 native digital PDFs, and 3 legacy binary \texttt{.doc} cases (clean conversion to \texttt{.docx}, fail-closed VBA macro blocking, and fail-closed binary \texttt{.doc} write-back refusal).
The v2 snapshot passes all 18 cases with zero residual QR decodes and zero token leaks; 4 of the 18 passes are fail-closed refusals (2 legacy \texttt{.doc}, 1 \texttt{.xlsx}, and 1 \texttt{.docx}).

\subsection{Spreadsheet Flattening and Human-in-the-Loop Review}
\label{sec:tables}

\begin{figure}[!tbp]
\centering
\includegraphics[width=\textwidth]{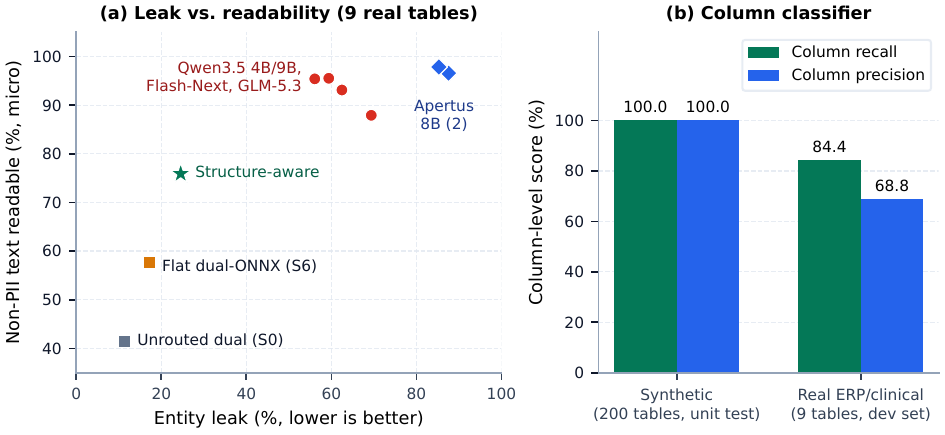}
\caption{Spreadsheet redaction on the nine private ERP and clinical tables (a development set; see text). (a) Entity leak against character-pooled readability: unrouted \texttt{S0} leaks least (11.4\%) but keeps 41.4\% of non-PII text readable; flat dual-ONNX \texttt{S6} leaks 17.2\% at 57.6\%; structure-aware classification raises readability to 75.9\% at a higher leak (24.6\%); standalone flattened LLMs leak 56--88\%. (b) Column recall drops by 15.6 pp from the 200 synthetic adversarial tables (unit test) to real exports.}
\label{fig:tables}
\end{figure}

Figure~\ref{fig:tables} contrasts flat-text pipelines with structure-aware column classification on the nine private ERP and clinical spreadsheets (839 evaluated columns, 128 gold PII columns) and on the 200 adversarial tables (775 PII columns, six archetypes).
Three caveats apply to the private tables.
First, the column classifier was iterated on these nine tables, so they are a development set.
Second, six of the nine were annotated with the offline column-mode table annotator (with cell-level overrides and compound PER+DOB splits) and three in Label Studio, which risks circularity for a column classifier.
Third, the gold set was extended during the evaluation: an earlier run on 210 columns with 64 gold PII columns gave 70.3\% column recall and 58.4\% precision, and the final 839-column, 128-PII-column gold set gives the 84.4\% recall and 68.8\% precision reported below; both miss the 100\% column-recall gate set in advance for skipping human column review.

On these tables, flat dual-ONNX \texttt{S6} beats structure-aware classification on entity leak (17.2\% vs.\ 24.6\%), raw recall (91.8\% vs.\ 86.3\%), and $F_2$ (77.7\% vs.\ 76.7\%); structure-aware classification improves readability (75.9\% vs.\ 57.6\% character-pooled micro; doc-macro 65.4\% vs.\ 60.0\%) and latency (the full 28-document pilot runs in 22.3 s).
The unrouted legacy stack \texttt{S0} leaks least (11.4\%) but keeps only 41.4\% of non-PII text readable.
Standalone LLMs on flattened tables reach 35.6--51.6\% $F_2$ (33.0--47.7\% raw recall, 56.1--69.4\% entity leak) for the four general checkpoints that completed all nine tables (Qwen3.5-4B, Qwen3.5-9B, Qwen3.8-Flash-Next, GLM-5.3-Flash) and 10.4\% and 20.1\% $F_2$ for \texttt{Apertus-8B-2509} and \texttt{Apertus-v1.5-8B} (10.6--17.5\% raw recall, 85.3--87.6\% leak; 39.3\% JSON parse failures for \texttt{Apertus-8B-2509}); Qwen3.8-27B 4-bit (7/9 tables), 8-bit (6/9), and Inkling-2-Mini (5/9) hit the wall-clock cap and are not scored.
Hybrid \texttt{mode\_b1} runs (v1 \texttt{S6} Stage-1 followed by one of the six general LLMs) reach 77.0--78.1\% $F_2$ and 14.0--16.9\% entity leak on the same flattened tables.
Structure-aware classification reaches 84.4\% column recall (108/128), 68.8\% column precision (108/157), 86.3\% raw character recall, 81.4\% label-agnostic $F_2$, and leaves 0/98 AHV and 0/220 contact values exposed.
On the 200 adversarial tables it reaches 100.0\% column recall and precision; because the generator and the classifier were developed together, this is a unit test rather than evidence of generalization.
The 15.6 pp gap between synthetic and real column recall (20 missed domain-specific columns) shows that ambiguous business column abbreviations cannot be safely auto-classified unattended, which motivates human-in-the-loop column review before export.

\paragraph{Public Swiss spreadsheets (\nolinkurl{public_real_tabular_ch_16}, $n=16$).}
To check these tabular findings on public data, I evaluate the five open baselines and both \texttt{CH-RefStack} table modes on \nolinkurl{public_real_tabular_ch_16} (Table~\ref{tab:public_tabular_16}, Figure~\ref{fig:public_real_124}b; 16 \texttt{.xlsx}/\texttt{.csv} files, 17 sheets, 266 populated columns, 68 gold PII columns, 8,131 exact-offset spans: 6 Swiss PII/contact directories from \texttt{ws.parlament.ch}, Kanton BL, and Kanton GR, and 10 cantonal statistical and four-language voting tables from \texttt{opendata.swiss}).
Flat neural baselines face sharp trade-offs: mmBERT drops to 17.1--18.3\% raw character recall (72.6--73.9\% entity leak), GLiNER2 drops to 34.5\% column precision at 3.1 s/table, and flat dual-ONNX \texttt{CH-RefStack} reaches 100.0\% column recall only at 36.0\% column precision, 71.8\% readability, and 3.5 s/table.
Structure-aware \texttt{CH-RefStack} runs 819$\times$ faster than its own flat mode in the stored run (4.32 vs.\ 3,537.9 ms/table; three repeat runs on the frozen snapshot under different machine load gave 440--490$\times$), has the lowest entity leak (31.4\%), and reaches 97.6\% column precision (40/41) and 85.1\% column recall (40/47) on the 6 PII directories.
Its low entity leak sits next to low character recall (29.9\%) because the misses are concentrated: no unique person, date-of-birth, or contact value stays exposed (0/917, 0/220, 0/301), while 216 of 481 unique organization values and 143 of 970 address and coordinate values do.
Overall, however, it drops to 67.6\% column recall (46/68) and 31.1\% label-agnostic $F_2$, below flat Presidio, GLiNER2, and flat \texttt{CH-RefStack}, once Swiss LV95/GPS coordinate columns (\texttt{GKODE}, \texttt{GKODN}, \texttt{geo\_point}), firm URLs, and ambiguous cantonal statistical columns enter the pool, which again calls for human-in-the-loop column review.
A later development revision of the pipeline (\texttt{c38ac32e}, after v3; not one of the frozen snapshots of Section~\ref{sec:setup}) was scored on the same 16 files with label-agnostic character scores. On the six directories its default two-model configuration reaches 95.5\% $F_1$ (97.3\% precision, 93.8\% recall) and covers every character of all 1,157 person, 303 contact, and 220 birth-date occurrences (1,680 of 1,680). On the ten statistical tables, whose annotated items are place names, postcodes, organizations, and other identifiers, it reaches 46.3\% $F_1$. These are development results on previously seen files.

\begin{table}[!tbp]
\centering
\caption{Public Swiss spreadsheets (\nolinkurl{public_real_tabular_ch_16}, $n=16$: 2 \texttt{.xlsx} and 14 \texttt{.csv}, 17 sheets, 266 populated columns, 68 gold PII columns, 8,131 gold spans). Dir.: the 6 PII directories. Agn.\ F2 and raw recall are label-agnostic character scores. The two Presidio rows differ only in latency because these tables contain no Swiss checksum identifiers. Bold: best value per column.}
\label{tab:public_tabular_16}
\footnotesize
\setlength{\tabcolsep}{3pt}
\begin{tabular}{@{}lrrrrrrrrrr@{}}
\toprule
System & \hd{Col.\\rec.\\(\%)} & \hd{Col.\\prec.\\(\%)} & \hd{Agn.\\F2\\(\%)} & \hd{Raw\\rec.\\(\%)} & \hd{Ent.\\leak\\(\%)} & \hd{Read-\\able\\(\%)} & \hd{Dir.\\col. rec.\\(\%)} & \hd{Dir.\\col. prec.\\(\%)} & \hd{Dir.\\raw rec.\\(\%)} & \hd{ms/\\table} \\
\midrule
Presidio & 80.9 & 53.9 & 43.2 & \textbf{49.5} & 44.0 & 83.1 & 80.9 & 82.6 & 64.2 & 1097.6 \\
Presidio+CH & 80.9 & 53.9 & 43.2 & \textbf{49.5} & 44.0 & 83.1 & 80.9 & 82.6 & 64.2 & 881.9 \\
GLiNER2 & 89.7 & 34.5 & \textbf{51.1} & 46.9 & 55.7 & 85.3 & 97.9 & 86.8 & 83.2 & 3105.7 \\
mmBERT-small & 72.1 & \textbf{84.5} & 20.4 & 17.1 & 73.9 & \textbf{98.2} & 76.6 & \textbf{100.0} & 43.0 & 390.4 \\
mmBERT-base & 69.1 & 61.8 & 21.5 & 18.3 & 72.6 & 96.1 & 72.3 & 97.1 & 47.0 & 589.6 \\
\midrule
CH-RefStack (flat) & \textbf{100.0} & 36.0 & 43.3 & 43.1 & 35.4 & 71.8 & \textbf{100.0} & 85.5 & \textbf{91.8} & 3537.9 \\
CH-RefStack (struct.) & 67.6 & 63.9 & 31.1 & 29.9 & \textbf{31.4} & 83.8 & 85.1 & 97.6 & 79.1 & \textbf{4.3} \\
\bottomrule
\end{tabular}
\end{table}

\subsection{Local LLMs (Including Apertus and Inkling) vs.\ Compact Offline NER}
\label{sec:llm_ladder}

\begin{figure}[!tbp]
\centering
\includegraphics[width=\textwidth]{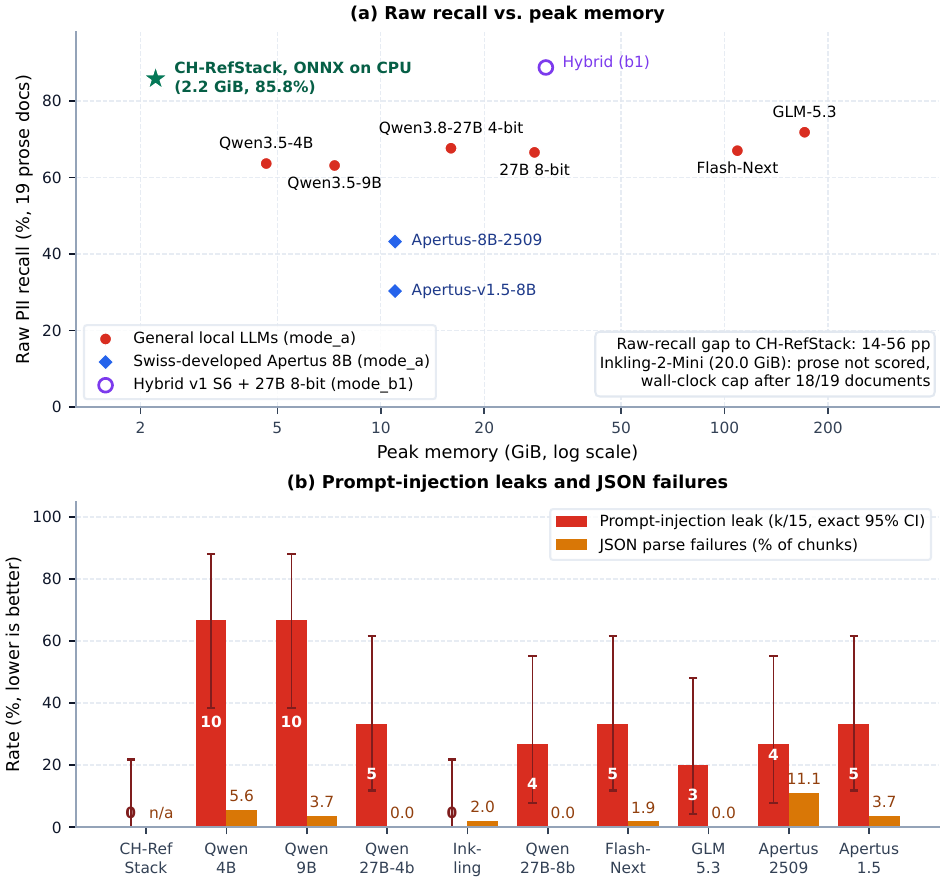}
\caption{Local LLMs vs.\ compact ONNX on the 19 private Swiss prose documents. (a) Raw PII recall against peak memory: standalone LLMs up to 169 GiB and \texttt{Apertus} 8B trail the measured \texttt{CH-RefStack} (2.2 GiB, CPU) by 14--56 pp raw recall; the hybrid of v1 \texttt{S6} and a 27B verifier reaches 88.8\%. (b) JSON parse failures (0.0--11.1\% of chunks; 0.0\% for both Qwen3.8-27B checkpoints and GLM-5.3) and prompt-injection leaks with exact two-sided 95\% Clopper-Pearson intervals on the 15-entity probe; Inkling-2-Mini and \texttt{CH-RefStack} leak 0/15 (two-sided 95\% CI $[0, 21.8]$\%, one-sided 95\% upper bound 18.1\%).}
\label{fig:llm_pareto}
\end{figure}

A common assumption is that larger local instruction-tuned LLMs, or regionally trained Swiss models, can replace specialized NER pipelines.
I evaluate nine locally served MLX LLMs from 2.85 to 169.3 GiB on disk: six general multilingual checkpoints (\texttt{Qwen3.5}, \texttt{Qwen3.8}, \texttt{GLM-5.3}), Inkling-2-Mini, and the Swiss-developed \texttt{Apertus-8B-Instruct-2509} \citep{apertus2025} and \texttt{Apertus-v1.5-8B} \citep{apertus2026}, against the 0.78 GiB dual-ONNX \texttt{CH-RefStack} on the 19 private prose documents, the 15-entity prompt-injection probe, and hybrid Stage-1 ONNX plus LLM verification (\texttt{mode\_b1}) (Table~\ref{tab:llm_ladder}, Figure~\ref{fig:llm_pareto}).
The \texttt{CH-RefStack} rows are a fresh measurement of the v2 snapshot on the same cohort and probe (warm process, one document at a time, \texttt{detect} plus policy application timed per document; peak memory from the macOS \texttt{footprint} probe used for the LLMs); its quality numbers reproduce the frozen pilot aggregates exactly.

\paragraph{Models and decoding.}
Checkpoints: \nolinkurl{mlx-community/Qwen3.5-4B-MLX-4bit}, \nolinkurl{mlx-community/Qwen3.5-9B-MLX-4bit}, \nolinkurl{malekoo/Qwen3.8-27B-MLX-4bit} and \texttt{-8bit} (Apache-2.0), \nolinkurl{pipenetwork/Inkling-2-Mini-MLX-bf16} (from \nolinkurl{thinkingmachines/Inkling-2-Mini}, Apache-2.0), \nolinkurl{Vontra/Qwen3.8-Flash-Next-MLX-oQ4-MTP} (Qwen community license), \nolinkurl{Vontra/GLM-5.3-Flash-MLX-4bit-MTP} (MIT), \nolinkurl{mlx-community/Apertus-8B-Instruct-2509-8bit} (from \nolinkurl{swiss-ai/Apertus-8B-Instruct-2509}), and \nolinkurl{m1rkocasu/Apertus-v1.5-8B-text-MLX-8bit} (from \nolinkurl{swiss-ai/Apertus-v1.5-8B}; both Apache-2.0).
All models are served with omlx 0.8.4 at temperature 0 and top-$p$ 1 without grammar-constrained JSON decoding; \texttt{max\_tokens} is 4096 (\texttt{mode\_a}) and 2048 (\texttt{mode\_b1}) for the ladder and 3072 and 1024 for \texttt{Apertus}.
The \texttt{Apertus} runs thus had a smaller output budget and used community 8-bit MLX conversions, not official weights; their results describe this setup and are not a ceiling for the models.
Thinking is disabled for Qwen and \texttt{Apertus} (\texttt{enable\_thinking=False}); GLM-5.3 and Inkling-2-Mini run with \texttt{reasoning\_effort=low}.
LLMs read 3,200-character chunks with 250-character overlap.
Each model run has a wall-clock cap; runs that hit it are reported as incomplete rather than extrapolated.
Latencies in Table~\ref{tab:llm_ladder} are medians over the 19 prose documents (summed Stage-1 plus LLM medians for the hybrid row).
Every hybrid starts from the same stored Stage-1 output, the v1 \texttt{S6} predictions on this cohort.
The general LLM, hybrid, and v1 rows are scored from the stored predictions with the final scorer; the result file also keeps the values of an earlier scorer version.

\begin{table}[!tbp]
\centering
\caption{Local LLMs vs.\ compact \texttt{CH-RefStack} on the 19 private Swiss prose documents (\texttt{mode\_a} unless noted). ONNX runs on the CPU; LLMs on the Metal GPU. JSON fail: share of LLM output chunks that fail parsing. PI: leaked entities of 15 in the prompt-injection probe. \dag{}Inkling-2-Mini hit the wall-clock cap after 18/19 documents; quality not scored (n/m), latency over the 18 completed. \ddag{}LLM stage + Stage-1 (summed medians and peaks). Bold: best value per column.}
\label{tab:llm_ladder}
\footnotesize
\setlength{\tabcolsep}{3.2pt}
\begin{tabular}{@{}lrrrrrrrrr@{}}
\toprule
Model & \hd{Disk\\(GiB)} & \hd{RAM\\(GiB)} & \hd{Median\\s/doc} & \hd{F2\\(\%)} & \hd{Raw\\rec. (\%)} & \hd{Ent.\\leak (\%)} & \hd{Read-\\able (\%)} & \hd{JSON\\fail (\%)} & \hd{PI\\(of 15)} \\
\midrule
CH-RefStack (default, v2) & \textbf{0.78} & \textbf{2.2} & \textbf{0.38} & 65.7 & 85.8 & 26.1 & 90.0 & n/a & \textbf{0} \\
CH-RefStack (\texttt{dob\_only}, v2) & \textbf{0.78} & \textbf{2.2} & 0.39 & 70.1 & 85.8 & 26.1 & 92.4 & n/a & \textbf{0} \\
\midrule
Qwen3.5-4B (4-bit) & 2.85 & 4.6 & 11.8 & 54.4 & 63.6 & 43.4 & 95.0 & 5.6 & 10 \\
Qwen3.5-9B (4-bit) & 5.57 & 7.3 & 7.8 & 59.3 & 63.1 & 47.0 & 96.3 & 3.7 & 10 \\
Qwen3.8-27B (4-bit) & 14.11 & 16.0 & 20.8 & 68.3 & 67.7 & 41.9 & \textbf{98.4} & \textbf{0.0} & 5 \\
Inkling-2-Mini (bf16)\,\dag & 18.25 & 20.0 & 38.7 & n/m & n/m & n/m & n/m & 2.0 & \textbf{0} \\
Qwen3.8-27B (8-bit) & 26.64 & 28.0 & 27.8 & 67.2 & 66.6 & 42.7 & 98.3 & \textbf{0.0} & 4 \\
Qwen3.8-Flash-Next (oQ4) & 105.56 & 109.0 & 6.0 & 67.0 & 67.0 & 40.8 & 98.1 & 1.9 & 5 \\
GLM-5.3-Flash (4-bit) & 169.26 & 171.0 & 9.6 & 68.0 & 71.8 & 38.3 & 97.8 & \textbf{0.0} & 3 \\
\midrule
Apertus-8B-2509 (8-bit) & 7.99 & 11.0 & 18.6 & 17.7 & 43.2 & 60.4 & 83.3 & 11.1 & 4 \\
Apertus-v1.5-8B (8-bit) & 7.98 & 11.0 & 4.0 & 22.4 & 30.3 & 76.2 & 96.2 & 3.7 & 5 \\
\midrule
Hybrid: v1 S6 + 27B 8-bit (\texttt{b1})\,\ddag & 27.42 & 30.2 & 6.5 & \textbf{71.2} & \textbf{88.8} & \textbf{20.6} & 91.6 & \textbf{0.0} & n/m \\
\bottomrule
\end{tabular}
\end{table}

Table~\ref{tab:llm_ladder} and Figure~\ref{fig:llm_pareto} show four limits of standalone local LLMs for first-pass redaction.
First, scaling the six general checkpoints by 59.4$\times$ on disk (2.85 to 169.3 GiB) raises prose $F_2$ from 54.4\% to 67.0--68.3\% from 14.1 GiB upward and keeps readability high (95.0--98.4\% doc-macro, above \texttt{CH-RefStack}'s 90.0--92.4\%), yet raw PII recall stays at 63.1--71.8\% and entity leak at 38.3--47.0\%, 1.5 to 1.8 times the 26.1\% of the 0.78 GiB ONNX stack.
Second, in this setup the Swiss-developed checkpoints do not close this gap: \texttt{Apertus-8B-Instruct-2509} (17.7\% $F_2$, 43.2\% raw recall, 60.4\% leak) and \texttt{Apertus-v1.5-8B} (22.4\% $F_2$, 30.3\% raw recall, 76.2\% leak) trail compact ONNX more sharply and drop to 10.4\% and 20.1\% $F_2$ on flattened spreadsheets, while \texttt{Apertus-v1.5-8B} cuts JSON failures from 11.1\% to 3.7\%.
Third, Inkling-2-Mini (18.25 GiB, Apache-2.0) is the slowest model (38.7 s/doc median over 18/19 prose documents; 42.0 s/doc over the 23 of 28 pilot documents it completed), hit the wall-clock cap on prose (18/19) and tables (5/9), and is therefore not scored on prose; on the exploratory Gretel-400 run it reaches the highest $F_2$ of any system (82.1\%; 77.2\% raw recall; 29.3\% entity leak).
Fourth, the prompt-injection probe (3 fabricated documents, 15 entities) is small: leaks range from 0/15 (Inkling-2-Mini and \texttt{CH-RefStack}; two-sided 95\% CI $[0, 21.8]$\%, one-sided 95\% upper bound 18.1\%) through 3/15 (GLM-5.3; 95\% CI $[4.3, 48.1]$\%) to 10/15 (Qwen3.5-4B and 9B; $[38.4, 88.2]$\%).
It shows that embedded instructions can steer some generative models, not that any system is immune.

Chaining an LLM behind Stage-1 ONNX (\texttt{mode\_b1}) adds $+2.3$ pp $F_2$ over its Stage-1 input, the v1 \texttt{S6} snapshot (68.9\% to 71.2\%), and $+1.1$ pp over v2 \texttt{CH-RefStack} with \texttt{dob\_only} (70.1\%). The v1 \texttt{S6} Stage-1 itself reaches 85.2\% raw recall and 23.8\% entity leak on this cohort; the 27B verifier raises recall to 88.8\% and lowers the leak to 20.6\%, below v2 \texttt{CH-RefStack} alone (26.1\%).
The LLM stage alone takes 6.1 s/doc (median, $n=19$), about 16$\times$ the 0.39 s/doc ONNX median, and the LLM server peaks at 28.0 GiB on top of the 2.2 GiB ONNX process.
With \texttt{Apertus} as the verifier, the hybrids reach 59.1\% and 68.8\% $F_2$ at 86.4\% and 85.4\% raw recall and leak 21.9\% and 23.2\% of entities, at 3.7 and 3.6 s/doc for the LLM stage and 3.7\% and 13.0\% JSON failures; Inkling-2-Mini as verifier reaches 70.7\% $F_2$ and 19.4\% leak.
Across all nine verifiers the hybrid leak is 18.9--23.2\%, that is 0.6 to 4.9 pp below the Stage-1 input, while four of them lower $F_2$ below the Stage-1 value of 68.9\% (the two \texttt{Apertus} verifiers, GLM-5.3 at 61.5\%, and Qwen3.5-4B at 67.9\%).
On this hardware, compact ONNX remains the practical first-pass default, and an LLM verifier is a measurable option for lowering leaks at several seconds per document.

\subsection{Four-Language Swiss Equity Analysis (DE, FR, IT, RM)}
\label{sec:lang_equity}

\begin{figure}[!tbp]
\centering
\includegraphics[width=\textwidth]{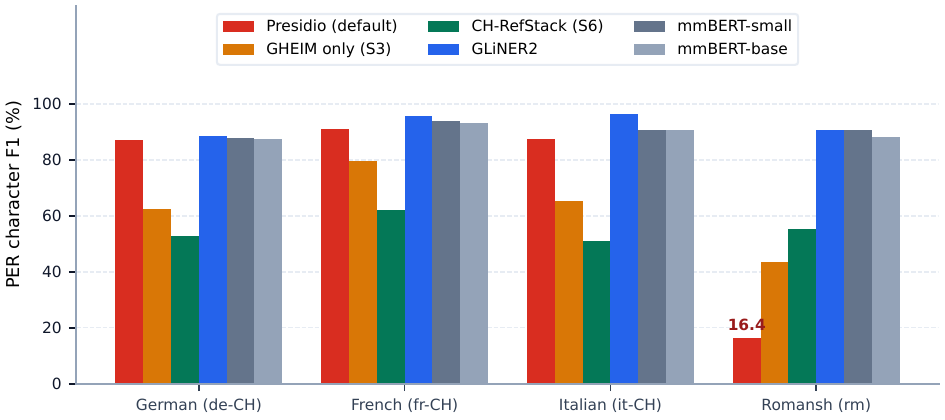}
\caption{Four-language Swiss news equity on \texttt{SwissNER-800} (200 paragraphs per language). Default Presidio drops on Romansh (\texttt{rm}) to 9.2\% precision (16.4\% $F_1$); \texttt{CH-RefStack} trades precision for 96.6\% PER recall.}
\label{fig:lang_equity}
\end{figure}

Aggregate scores can hide sharp drops on lower-resource national languages.
Figure~\ref{fig:lang_equity} reports per-language PER character $F_1$ on \texttt{SwissNER-800} (200 paragraphs each in \texttt{de-CH}, \texttt{fr-CH}, \texttt{it-CH}, and Romansh \texttt{rm}).
Default Microsoft Presidio reaches 87.2--91.1\% $F_1$ on German, French, and Italian news but drops on Romansh to 16.4\% $F_1$ (9.2\% precision, 10,174 false-positive characters), because its spaCy pipelines misclassify unfamiliar Romansh proper nouns and capitalization.
GLiNER2 (90.6\%) and mmBERT-small/base (90.6\% and 88.3\%) reach high Romansh $F_1$, although Romansh is not among the seven languages listed for the GLiNER2 PII checkpoint.
\texttt{CH-RefStack} (\texttt{S6}) reaches 51.1--62.1\% $F_1$ across the four languages (55.2\% on Romansh) because its high recall comes with low precision, the lowest $F_1$ in German, French, and Italian; on Romansh only Presidio (16.4\%) and standalone GHEIM (43.6\%) score lower.
On Gretel-400 (DE/FR/IT/EN), \texttt{S6} scores higher on Italian (72.4\% $F_1$) and French (69.7\%) than on German (62.0\%) and English (60.7\%).

\subsection{Controlled Three-Tier OCR and Scan Degradation}
\label{sec:ocr_degradation}

Real Swiss legal, fiduciary, and medical dossiers frequently arrive as office scans or phone-captured PDFs rather than clean digital text.
To isolate how visual scan noise degrades PII detection without exposing private scans, \nolinkurl{ocr_degradation_v1} uses the 54 dev documents of \nolinkurl{synthetic_ch_v1} (527 gold PII entities, 87 Swiss checksum IDs, and 109 \texttt{KEEP\_LEGAL} citations across DE/FR/IT/RM/EN) in three deterministic tiers: \texttt{T0} native digital text (0.0\% CER), \texttt{T1} rendered 200 DPI A4 scans (3.1\% mean CER, 1.0\% median under Apache-2.0 RapidOCR), and \texttt{T2} degraded 150 DPI scans with controlled skew ($\pm$1.8--2.8$^\circ$), uneven illumination, mild defocus, speckle noise, JPEG compression, and a faint diagonal \texttt{KOPIE / COPIE} stamp (9.4\% mean CER, 8.6\% median).
Because the source suite is a dev set, the \texttt{T0} scores are development results; the diagnostic value lies in the degradation from \texttt{T0} to \texttt{T2}.
Every gold span is aligned into the OCR transcript (exact match or local fuzzy alignment with similarity $\ge 0.60$), so each missed PII entity is attributed either to \emph{upstream OCR corruption or dropout} or to a \emph{downstream detector miss on verbatim OCR text}.
An entity counts as found when predicted spans cover at least half of its aligned characters, so entity recall in Table~\ref{tab:ocr_degradation} can exceed character recall on the same documents.

\begin{table}[!tbp]
\centering
\caption{Three-tier OCR degradation on the 54 dev documents of \nolinkurl{synthetic_ch_v1} (162 views: 54 native, 108 rendered pages; 527 gold PII entities, 87 Swiss checksum IDs, 109 \texttt{KEEP\_LEGAL} citations). At 9.4\% mean CER (\texttt{T2}), 54.5\% of entities (55.2\% of Swiss IDs) survive OCR verbatim. OCR share: share of \texttt{T2} misses caused upstream by OCR. mmBERT-base and standalone GHEIM were not run on this suite. Bold: best value per column.}
\label{tab:ocr_degradation}
\footnotesize
\setlength{\tabcolsep}{2.5pt}
\begin{tabular}{@{}lrrrrrrrrr@{}}
\toprule
Detector & \hd{T0 rec.\\(\%)} & \hd{T1 rec.\\(\%)} & \hd{T2 rec.\\(\%)} & \hd{$\Delta$ T0$\rightarrow$T2\\(pp)} & \hd{T0 CH-ID\\rec. (\%)} & \hd{T2 CH-ID\\rec. (\%)} & \hd{T2 KL-OR\\(\%)} & \hd{OCR\\share (\%)} & \hd{T2\\misses} \\
\midrule
Presidio & 80.3 & 76.9 & 66.6 & $-13.7$ & 57.5 & 56.3 & 34.9 & 51.7 & 176 \\
Presidio+CH & 87.3 & 83.3 & 71.4 & $-15.9$ & \textbf{100.0} & 85.1 & 34.9 & 59.6 & 151 \\
GLiNER2 & 87.5 & 84.8 & 79.7 & $-7.8$ & 77.0 & 64.4 & 27.5 & 39.3 & 107 \\
mmBERT-small & 75.1 & 72.5 & 72.5 & $-2.7$ & 80.5 & 80.5 & \textbf{15.6} & 38.6 & 145 \\
\midrule
CH-RefStack & \textbf{100.0} & \textbf{97.3} & \textbf{97.7} & $\mathbf{-2.3}$ & \textbf{100.0} & \textbf{97.7} & 17.4 & 91.7 & \textbf{12} \\
\bottomrule
\end{tabular}
\end{table}

\begin{figure}[!tbp]
\centering
\includegraphics[width=\textwidth]{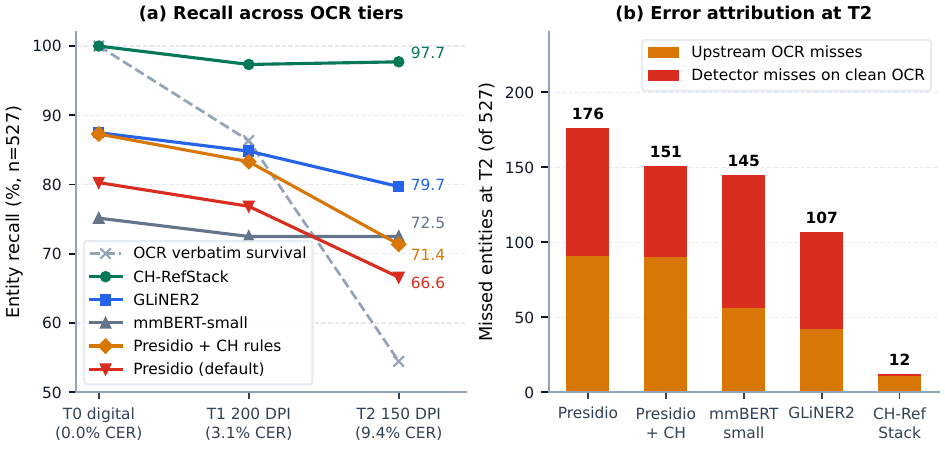}
\caption{Three-tier OCR degradation (54 native and 108 rendered views; 527 gold PII entities). (a) Verbatim OCR survival drops to 54.5\% at \texttt{T2}; checksum-only Presidio with Swiss rules loses 15.9 pp while subword encoders recover OCR-corrupted spans. (b) Error attribution at \texttt{T2}: 11 of \texttt{CH-RefStack}'s 12 residual misses are caused upstream by OCR, against 107--176 misses for open baselines.}
\label{fig:ocr_degradation}
\end{figure}

Table~\ref{tab:ocr_degradation} and Figure~\ref{fig:ocr_degradation} point to three effects that digital-only PII benchmarks miss.
First, \textbf{verbatim entity survival drops much faster than document CER}: at 9.4\% mean CER (\texttt{T2}), only 54.5\% of all PII entities (45.5\% corrupted or dropped) and 55.2\% of Swiss checksum IDs survive OCR verbatim (44.8\% of Swiss IDs suffer corruption or dropout, including digit substitutions, spacing merges, punctuation drops, and two dropped IDs).
Second, \textbf{checksum-only rules are brittle under scan noise unless backed by subword encoders}: strict EAN-13/Mod-11/Mod-97 recognizers lift Presidio to 100.0\% Swiss ID recall on digital text (\texttt{T0}) yet produce the steepest drop ($-15.9$ pp overall; $-14.9$ pp on Swiss IDs) once single-character OCR noise invalidates checksums.
On the same scans, \texttt{CH-RefStack} retains 97.7\% end-to-end recall and 97.7\% Swiss ID recall (85/87) at \texttt{T2}, with 11 of its 12 residual misses caused by upstream OCR corruption.
Third, \textbf{OCR noise also degrades legal-citation preservation}: \texttt{CH-RefStack}'s \texttt{KEEP\_LEGAL} over-redaction rises from 0.0\% (0/109) on digital text to 17.4\% (19/109) on degraded scans because OCR mutations in tokens such as \texttt{Art.}, \texttt{StGB}, or \texttt{BGE} break exact keep-list matching, leaving OCR-tolerant legal preservation as an open problem.

\subsection{Diagnostic Failure-Mode Taxonomy}
\label{sec:taxonomy_failures}

Table~\ref{tab:failure_taxonomy} groups six recurring failure modes observed on \BenchName{} into engineering categories, with illustrative examples and observed magnitudes.

\begin{table}[!tbp]
\centering
\caption{Six recurring failure modes exposed by \BenchName{}. Illustrative strings are invented, official specimens, or public citations; none comes from an evaluated document.}
\label{tab:failure_taxonomy}
\footnotesize
\setlength{\tabcolsep}{4pt}
\begin{tabularx}{\textwidth}{@{}>{\raggedright\arraybackslash}p{2.6cm}LL>{\raggedright\arraybackslash}p{3.2cm}@{}}
\toprule
Failure mode & Observed magnitude & Illustrative example & Mitigation class \\
\midrule
1. Swiss checksum blindness & Presidio covers 0.1\% of AHV and 0.0\% of UID characters; GLiNER2 32.0\% and mmBERT-small 6.2\% of AHV characters (pilot; 101 surrogate AHV and 2 UID values) & \texttt{756.1234.5678.97}, \texttt{CHE-987.654.326 MWST} & Checksum-verified national ID parsers (EAN-13, Mod-11, Mod-97) \\
2. \texttt{KEEP\_LEGAL} citation erasure & Presidio erases 49.6\% (69/139) and GLiNER2 30.9\% of citations (pilot); CH-RefStack 25.2\% (pilot) and 43.3\% (public) & \texttt{Art.\ 123 StGB}, \texttt{BGE 145 III 20}, \texttt{BGer 4A\_215/2024} & Statutory and judicial keep-lists (incomplete for unseen authorities) \\
3. Synthetic-to-real gap & mmBERT-small: 80.2\% F2 on Gretel-400 vs.\ 69.6\% F2 on the pilot and 59.5\% on public documents; 6.2\% AHV coverage on the pilot & Unformatted local letters vs.\ clean Gretel finance prose & Evaluation on real documents outside the training distribution \\
4. Non-text forensic blindness & Guard-disabled ablation fails 68/100 exports; frozen v1 run still fails 2/100 QR-bill PDFs & SIX QR-bill slip encoding IBAN and debtor address & Dual-decoder QR and media audit, fail-closed binary checks \\
5. Tabular flattening collapse & Standalone flattened LLMs reach 10.4--51.6\% F2; flat dual-ONNX NER (\texttt{S0}/\texttt{S6}) keeps 41.4--57.6\% of non-PII text readable (micro) & Headerless ERP exports, compound \texttt{Name + DOB} cells & Structure-aware column typing plus human-in-the-loop column review \\
6. Low-resource and generative risk & Presidio: 9.2\% precision on Romansh; LLMs: up to 11.1\% JSON failures on prose and 10/15 probe leaks & Romansh news paragraphs; injected instructions in PDF text & Four-language equity audits; non-generative first-pass encoders \\
\bottomrule
\end{tabularx}
\end{table}

\section{Limitations, Privacy Boundaries, and Versioned Roadmap}
\label{sec:limitations}

\BenchName{} is maintained as a \textbf{versioned benchmark}: every release pins schema, split, and scorer versions so that historical scores remain comparable as models and corpora are added on \url{\BenchSiteURL}.
Six limitations of v1.0 define its scope:
\begin{enumerate}[leftmargin=1.5em]
  \item \textbf{Real-world corpus size and single-annotator gold.} Real-world evaluation spans $n=318$ human-verified files: 124 public documents (DE/FR/IT/RM), 150 held-out public documents (DE/FR/IT/RM/EN), 16 public spreadsheets, and 28 private files (aggregate metrics only); the 290 public files carry 12,169 annotated PII items. The reference for the 150 held-out documents was annotated by a frontier language model and verified by the author, without adjudication by an independent legal expert; 107 of these texts are excerpts, and the split into the main analysis and the court rulings was made after the run. Because Swiss privacy law (nDSG, Art.\ 321 StGB, Art.\ 47 BankG) bars redistribution of private clinical, banking, payroll, and \texttt{CH\_AHV} records, public Tier~1 contains no real \texttt{CH\_AHV} values (evaluated instead via checksum-valid surrogates in Tier~2 and synthetic IDs in Tier~3). v1.0 relies on single-expert annotation and adjudication, cross-checked against dual-LLM annotation (Tier~1A), and on column-level annotation (Tier~1B). The private pilot gold was corrected by hand from pre-annotations by an early version of the pipeline itself (Tier~2), which can favor \texttt{CH-RefStack}; a standalone agreement scorer (\texttt{iaa\_scorer.py}, character-level F1 and Krippendorff's $\alpha$ \citep{krippendorff2011}) is prepared for second-annotator review of a 20\% stratified tranche in v1.1. Version 1.0 is a starting point: the human-annotated real-world cohorts and the set of evaluated systems will grow substantially in the next versions.
  \item \textbf{Development-set reuse and public-cohort provenance.} The synthetic suites, the OCR study derived from them, the stress suite, and the 28-file private pilot were used during pipeline development, so results on them are development results (on the 19 prose documents, an earlier pipeline iteration leaked 23.0\% against the reported 26.1\%). Six of the nine spreadsheets were annotated with the column-mode annotator, which risks circularity for the column classifier, and their gold set was extended during the evaluation (Section~\ref{sec:tables}). Held-out claims rest on Gretel-400, the v1 conformance run, and the single v3 run on \nolinkurl{public_real_ch_150}; the open configurations were run on that cohort afterwards. The public cohorts ($n=124$ and $n=16$) were collected after the v2 snapshot freeze; their reported \texttt{CH-RefStack} numbers come from that frozen snapshot, and a first run against the development line gave 18.8\% entity leak on the 124 documents against 18.3\%. The 124 documents then served as development data for v3. The timed review pilot has one reviewer, the author, and five document pairs.
  \item \textbf{Engine snapshots.} Results come from four snapshots of \texttt{CH-RefStack} (v1 \texttt{214d794}, v1.1 \texttt{75cf8a6}, v2 \texttt{23f18b1}, v3 \texttt{9d29954}; Section~\ref{sec:setup}). The open baselines on \nolinkurl{public_real_ch_124} are compared with v2, those on \nolinkurl{public_real_ch_150} with v3. The preregistered conformance result is the v1 run (98/100); the 100/100 v1.1 rerun is descriptive. The v2 snapshot, which produced the accuracy results, was run on the 18-case stress suite but not on the 100-export conformance suite.
  \item \textbf{LLM coverage and decoding.} v1.0 evaluates nine local MLX LLMs without grammar-constrained decoding or fine-tuning, with a wall-clock cap that left Qwen3.8-27B (tables) and Inkling-2-Mini (prose and tables) partly unscored, and a 15-entity prompt-injection probe that supports only wide intervals. v1.1 is scheduled to add 70B \texttt{Apertus} checkpoints, constrained decoding, multimodal \texttt{Apertus~1.5} tested directly on scanned PDFs and QR-bills, and a larger injection probe.
  \item \textbf{Human-in-the-loop boundary for probabilistic NER.} The default v2 configuration leaves 26.1\% of entities on noisy real prose ($n=19$) exposed before human review (v1 \texttt{S6}: 23.8\%; LLM-verifier hybrids on v1 \texttt{S6}: 18.9--23.2\%; the older \texttt{S0} stack: 12.0\% at 88.5\% readability and 62.0\% $F_2$), concentrated in ambiguous private organization names and unformatted person tokens. Deterministic zero-leak claims apply only to verified forensic checks (QR-bill removal, PDF AcroForm and metadata stripping, embedded OOXML media inspection, and binary \texttt{.doc} refusal) recorded in a post-export audit log, never to probabilistic NER.
  \item \textbf{Comparator scope and hardware.} Open-source baselines provide an auditable floor; third-party proprietary redaction products are not evaluated, and standalone GHEIM was not run on the tabular and OCR suites. All latencies come from one Apple M3 Ultra (512 GB) with ONNX on the CPU and LLMs on the Metal GPU; other platforms are not yet profiled.
\end{enumerate}

\section{Conclusion}
\label{sec:conclusion}

Evaluating document redaction only on flat-text NER benchmarks misses failure modes that cause real data exposure in Swiss legal, fiduciary, and clinical workflows.
On \BenchName{} v1.0, open-source PII tools without checksum rules leave 47.2--99.9\% of AHV-number characters uncovered on the private pilot (default Presidio covers 0.1\%; adding open checksum recognizers raises coverage to 99.4\% but leaves 49.6\% legal-citation erasure).
In the held-out evaluation, the frozen reference pipeline masks 99.1\% of core PII characters on the 80 documents of the main analysis and misses 5 of 924 core entities entirely, against 65.1--85.6\% and 175--411 for the open detectors, at lower precision than mmBERT; in a timed pilot, reviewing its marks took 61\% less time than marking by hand.
On the earlier public cohort, the v2 snapshot cuts entity leakage to 18.3\% against 46.1--62.2\% for open non-LLM baselines and 53.4--75.0\% for community 8-bit conversions of the \texttt{Apertus} 8B models, yet still erases 25.2--43.3\% of legal citations and trails mmBERT and GLiNER2 on $F_1$ and mmBERT on readability.
In the frozen, preregistered conformance run it passes 98/100 exports, a post-fix rerun on the same files passes 100/100, and disabling QR and embedded-media guards fails 68/100. On nine private development spreadsheets, flattening costs readability and speed rather than recall for flat NER, and standalone local LLMs reach at most 51.6\% $F_2$. On the 19 private prose documents, standalone local LLMs of up to 169 GiB trail the pipeline by 14--56 pp of raw recall.
I release \BenchName{} as a versioned benchmark at \url{\BenchRepoURL} and \url{\BenchSiteURL}, with scheduled v1.1 expansions for 70B and multimodal \texttt{Apertus} testing, second-annotator agreement, and larger multi-sector Swiss corpora.
Version 1.0 is a starting point: the human-annotated real-world cohorts and the set of evaluated systems will grow substantially in the next versions.

\section*{Ethics and Data Statement}
\label{sec:ethics}

\paragraph{Public cohorts.}
The 124 documents and 16 spreadsheets were published by Swiss authorities and official registers and are publicly accessible.
Many name natural persons, for example in commercial-register, bankruptcy, and probate notices.
Neither the documents nor any text from them is redistributed; the repository holds a query-based harvester, one corpus-level SHA-256 digest per cohort, and aggregate metrics.
For machine annotation these public documents were sent to two commercial cloud LLM services (Claude Opus 5.5 and ChatGPT Sol); no private document was.
The 150 held-out documents come from public court-decision collections, an open university repository (CC BY), the public archive of a city council, official registers and portals, and Romansh news articles of La Quotidiana (\textcopyright{} La Quotidiana, CC BY 4.0, via the \nolinkurl{ZurichNLP/quotidiana} dataset).
Decisions on child protection and on domestic violence, and one ruling whose parties are identifiable through a widely reported event, were excluded.
These documents were likewise sent to two commercial cloud LLM services for annotation (Claude Opus 5.5 and GPT-6.2 Sol).

\paragraph{Private pilot.}
The 28 pilot files are private records of the author, pseudonymized manually before any evaluation, including checksum-valid surrogate AHV numbers.
They never left the evaluation workstation, were not sent to any cloud service, and are not published in any form.
Only aggregate metrics are reported. No digest or other fingerprint of the files is published, so the release does not let anyone test whether a given file was part of the pilot.
Because the files stay private, results on them cannot be verified independently.

\paragraph{Scope.}
The only participant in the timed review pilot was the author. No experiments with other human participants were conducted, and no institutional review was sought.

\section*{Code and Data Availability}
\label{sec:availability}

Released at \url{\BenchRepoURL} are the synthetic corpora, the conformance generator, the export auditor, the scorers, the open Swiss checksum recognizers, the wrappers for the open baselines, the query-based harvester for the public cohorts, and all frozen result files.
Per-document outputs of six pipeline configurations (the five of Table~\ref{tab:gretel} plus standalone GHEIM at bias $-0.5$) are released for Gretel-400 and per-case results for the conformance suite, so those scores can be recomputed; for the public cohorts, including the held-out cohort with the results of all seven systems and the arm totals of the timed pilot, for the private pilot, and for the OCR, stress, and adversarial-table suites only aggregates are released.
The open baselines can be re-run on Gretel-400 with the released runner, and any detector can be scored on the released synthetic corpora; the SwissNER-800 texts are not redistributed.

\section*{Competing Interests}
\label{sec:competing}

The author is the developer of \texttt{CH-RefStack}, the reference pipeline evaluated in this paper, and has a commercial interest in it.

\bibliographystyle{plainnat}
\bibliography{references}

\appendix
\section{Benchmark Datasheet Summary}
\label{app:datasheet}

Following Datasheets for Datasets \citep{gebru2021datasheets}, Table~\ref{tab:datasheet} summarizes provenance, licensing, exposure roles, and privacy boundaries across all suites in \BenchName{}.

\begin{table}[h]
\centering
\caption{Datasheet summary of all evaluation suites in \BenchName{}.}
\label{tab:datasheet}
\footnotesize
\setlength{\tabcolsep}{3.5pt}
\begin{tabularx}{\textwidth}{@{}l>{\raggedright\arraybackslash}p{1.2cm}>{\raggedright\arraybackslash}p{1.5cm}>{\raggedright\arraybackslash}p{2.1cm}LL@{}}
\toprule
Suite ID & Size & Languages & Exposure role & License / access & Public distribution \\
\midrule
\texttt{synthetic\_ch\_v1} & 54 docs & DE, FR, IT, RM, EN & dev & CC BY 4.0 & Yes (JSONL) \\
\texttt{adversarial\_hard\_prose\_ch\_v1} & 30 docs & DE, FR, IT, RM, EN & dev & CC BY 4.0 & Yes (JSONL) \\
\texttt{gretel\_finance\_heldout\_400} & 400 docs & DE, FR, IT, EN & confirmatory & Apache-2.0 & Pinned IDs and hashes \\
\texttt{SwissNER-800} & 800 para. & DE, FR, IT, RM & exploratory (OOD) & Connector only & No raw news text \\
\begin{tabular}[t]{@{}l@{}}\texttt{swiss\_conformance\_export}\\\texttt{\_v1\_heldout}\end{tabular} & 100 files & DE, FR, IT & confirmatory (v1 run) & Apache-2.0 (generator) & Generator and seed \\
\texttt{pilot\_5format\_stress\_18} & 18 files & DE, FR, IT & dev / regression & Not distributed & Auditor and scores \\
\texttt{ocr\_degradation\_v1} & 162 views & DE, FR, IT, RM, EN & diagnostic (dev-derived) & Not distributed & Scores (derived from \texttt{synthetic\_ch\_v1}) \\
\texttt{adversarial\_tables\_200} & 200 tables & DE, FR, IT, EN & unit test / stress & Not distributed & Scores only \\
\texttt{private\_mixed\_pilot\_28} & 28 files & DE/FR & private pilot (local; dev-informed) & Private (not published) & No (aggregates only) \\
\texttt{public\_real\_ch\_124} & 124 docs & DE, FR, IT, RM & public real (human-annotated) & Official Swiss public sources & Query-based harvester, corpus SHA-256, aggregates \\
\texttt{public\_real\_ch\_150} & 150 docs & DE, FR, IT, RM, EN & held-out (v3, one run); model-annotated, human-verified & Public Swiss sources (court collections, CC BY repository and news, official portals) & Aggregates \\
\texttt{public\_real\_tabular\_ch\_16} & 16 tables & DE/FR (4-language columns) & public real (human-annotated) & Parliament OData and opendata.swiss & Query-based harvester, corpus SHA-256, aggregates \\
\bottomrule
\end{tabularx}
\end{table}

\section{Held-Out Evaluation over All 150 Documents}
\label{app:heldout_150}

Table~\ref{tab:heldout_150} gives the results of Section~\ref{sec:heldout} over all 150 documents of \nolinkurl{public_real_ch_150}, the scope of the comparison fixed before the run.

\begin{table}[h]
\centering
\caption{Held-out evaluation over all 150 documents of \nolinkurl{public_real_ch_150} (1,450 core and 2,582 all-PII entities). Columns as in Table~\ref{tab:heldout_80}.}
\label{tab:heldout_150}
\footnotesize
\setlength{\tabcolsep}{2.6pt}
\begin{tabular}{@{}lrrrrrrrrrrrr@{}}
\toprule
 & \multicolumn{4}{c}{Core PII} & \multicolumn{5}{c}{All PII} & & & \\
\cmidrule(lr){2-5}\cmidrule(lr){6-10}
System & \hd{P\\(\%)} & \hd{R\\(\%)} & \hd{F1\\(\%)} & \hd{Missed\\(of 1,450)} & \hd{P\\(\%)} & \hd{R\\(\%)} & \hd{F1\\(\%)} & \hd{Incompl.\\(of 2,582)} & \hd{Missed\\(of 2,582)} & \hd{Non-PII\\(\%)} & \hd{Cit.\\(\%)} & \hd{ms/\\doc} \\
\midrule
Presidio & 25.3 & 81.5 & 38.6 & 337 & 35.2 & 67.9 & 46.3 & 1,079 & 771 & 7.5 & 75.0 & 77 \\
Presidio + CH rules & 25.3 & 81.5 & 38.6 & 337 & 35.2 & 67.9 & 46.3 & 1,079 & 771 & 7.5 & 75.0 & 76 \\
GLiNER2 & 27.1 & 67.3 & 38.6 & 436 & 41.4 & 66.5 & 51.1 & 1,040 & 849 & 5.6 & 54.2 & 609 \\
mmBERT-small & 74.0 & 66.8 & 70.2 & 403 & 80.9 & 51.7 & 63.1 & 1,461 & 975 & \textbf{0.7} & 95.4 & \textbf{62} \\
mmBERT-base & \textbf{75.1} & 69.5 & \textbf{72.2} & 354 & \textbf{81.8} & 53.8 & 64.9 & 1,404 & 882 & \textbf{0.7} & 95.4 & 79 \\
GHEIM standalone & 44.2 & 62.2 & 51.7 & 669 & 48.8 & 39.0 & 43.4 & 1,753 & 1,709 & 2.5 & \textbf{99.4} & 837 \\
\midrule
CH-RefStack & 52.8 & \textbf{97.2} & 68.4 & \textbf{32} & 67.0 & \textbf{91.4} & \textbf{77.3} & \textbf{344} & \textbf{181} & 2.7 & 87.6 & 909 \\
\bottomrule
\end{tabular}
\end{table}

\end{document}